\documentclass{article}
\usepackage{microtype,graphicx,booktabs,array}
\usepackage{amsmath,amssymb,amsthm}
\usepackage{enumitem}
\newtheorem{proposition}{Proposition}
\usepackage{longtable}
\usepackage{hyperref}

\usepackage[preprint]{icml2026}

\newcommand{\db}{\ensuremath{d_b}}
\newcommand{\sigmatrain}{\ensuremath{\sigma_{\mathrm{train}}}}
\newcommand{\deadzone}{\ensuremath{\kappa}}
\newcommand{\penaltyweight}{\ensuremath{\gamma}}

\newcommand{\missing}[1]{\textit{Incomplete}\if\relax\detokenize{#1}\relax\else\,{\scriptsize(#1)}\fi}

\providecommand{\Fw}{\pi_{\mathrm f}}          %
\providecommand{\Bw}{\pi_{\mathrm b}}          %
\providecommand{\db}{d_{\mathrm b}}            %
\providecommand{\dmin}{d_{\min}}
\providecommand{\Pool}{\mathcal{P}}
\providecommand{\PoolF}{\mathcal{P}_{\!\mathrm f}}
\providecommand{\PoolB}{\mathcal{P}_{\!\mathrm b}}
\providecommand{\Enc}{E}
\providecommand{\Pred}{F}
\providecommand{\lvl}[1]{^{(#1)}}
\providecommand{\Cost}{C}
\providecommand{\pen}{\operatorname{pen}}
\providecommand{\score}{\operatorname{score}}
\providecommand{\concat}{\mathbin{\Vert}}
\providecommand{\Ours}{\textsc{FoBA}}   %

\usepackage{algorithm,algorithmic}
\icmltitlerunning{Forward Proposals, Backward Anchors}

\begin{document}
\twocolumn[
\icmltitle{Forward Proposals, Backward Anchors: Bidirectional Planning in Hierarchical World Models}
\begin{icmlauthorlist}
\icmlauthor{Yican Zhao}{tias,zju}
\icmlauthor{Haoyu Liu}{sustech}
\icmlauthor{Ruizhe Wang}{tias}
\icmlauthor{Bolin Yang}{tias,zju}
\\
\icmlauthor{Miao Xu}{casia}
\icmlauthor{Fuji Yang}{tias}
\icmlauthor{Bingo Wing-Kuen Ling}{tias}
\icmlauthor{Zelin Zang}{tias}
\end{icmlauthorlist}
\icmlaffiliation{tias}{Tsientang Institute for Advanced Study, Hangzhou, China}
\icmlaffiliation{zju}{Zhejiang University, Hangzhou, China}
\icmlaffiliation{sustech}{Southern University of Science and Technology, Shenzhen, China}
\icmlaffiliation{casia}{Institute of Automation, Chinese Academy of Sciences, Beijing, China}
\icmlcorrespondingauthor{Fuji Yang}{fjyang@tias.ac.cn}
\icmlcorrespondingauthor{Bingo Wing-Kuen Ling}{wkling@tias.ac.cn}
\icmlcorrespondingauthor{Zelin Zang}{zangzelin@gmail.com}
\icmlkeywords{hierarchical world models, visual planning, bidirectional planning}
\vskip 0.08in
]
\printAffiliationsAndNotice{}

\begin{abstract}
Hierarchical world models plan from pixels by searching for action
sequences whose predicted outcome matches a goal. Every plan grows
forward from the current state, so when the direct route is blocked the
most promising candidates all lead into the obstacle. We introduce \Ours, a planner for frozen
hierarchical JEPA models that pairs learned \emph{forward proposals} with
a backward module. The module generates \emph{backward anchors}, candidate plan endings
conditioned on the goal that are spliced onto forward prefixes, and a
reachability head that rejects splices moving away from the goal and
ranks all candidates with a penalty calibrated to its held-out error. Without
fine-tuning the world model, \Ours{} beats every released LeWM, H-JEPA and
HWM model with its official planner on all seven standard and hard tasks
of Push-T, Cube, AntMaze and FourRoom. On the same frozen model it lifts
the official planner's success rate by up to $47$ percentage points (pp), from $56.5\%$ to $96.8\%$ on
Cube, $68.7\%$ to $96.3\%$ on AntMaze, $55.0\%$ to $95.8\%$ on a hard
FourRoom layout and $3.5\%$ to $50.5\%$ on the hardest one, using no more model FLOPs per episode than the official planner ($63\%$
of them on AntMaze). With search budgets of up to eight times the default,
the official planner's best tested configuration stays $5$ to $39$ pp below
\Ours. On harder task
variants the backward module adds up to $12.7$ pp and cuts closed-door
stalls by a quarter.
\end{abstract}

\section{Introduction}
\label{sec:intro}

\begin{figure*}[t]
\centering
\includegraphics[width=\textwidth]{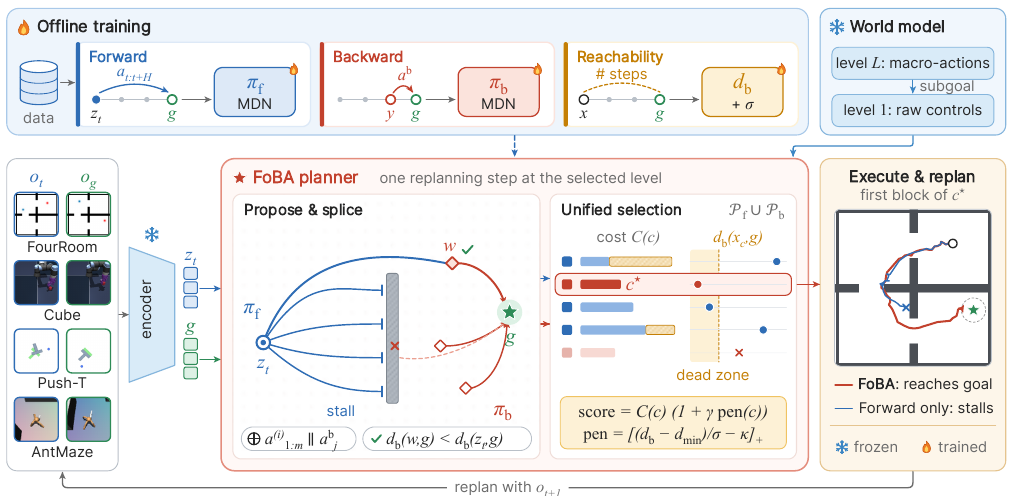}
\caption{\textbf{Overview of \Ours.} \emph{Top:} offline, from reward-free
training data only, we fit a forward proposal policy $\Fw$, a backward policy
$\Bw$ that predicts the last action $a^{\mathrm b}$ into the goal and its
predecessor $y$, and a reachability head $\db$ with calibrated error
$\sigma$; the hierarchical world model stays frozen. \emph{Middle:} at each
replanning step of the one level that carries the backward module
(Section~\ref{sec:practical}), forward proposals fan out from $z_t$ and several
stall at an obstacle; backward anchors are spliced onto forward prefixes and
kept only if the junction $w$ is closer to the goal,
$\db(w,g)<\db(z_t,g)$ (Eq.~\ref{eq:verify}). All candidates
$\PoolF\cup\PoolB$ are ranked by one score, $\Cost(c)\,(1+\gamma\,\pen(c))$,
whose penalty is zero inside the dead zone (Eqs.~\ref{eq:pen}--\ref{eq:score}).
\emph{Right:} the agent executes the first block of $c^\star$ and replans; on
this FourRoom task forward proposals alone stall at a doorway (blue), while
\Ours{} reaches the goal (red).}
\label{fig:method}
\end{figure*}

A world model that predicts in a learned latent space turns control into
search. The planner encodes the observation and the goal, imagines the
consequences of candidate action sequences, and executes the first steps of
the one that ends closest to the goal \citep{lecun2022path,zhou2024dinowm}.
Hierarchical JEPA models extend this recipe to long horizons by predicting
at several timescales: a slow level chooses subgoals and a fast level
reaches them \citep{zhang2026hwm,zhang2026hjepa,sobal2025hjepa}. The search
procedure has not changed with them. Plans are sampled around a prior at
the current state and refined by gradient descent on the distance between
the predicted end state and the goal. Every candidate grows \emph{forward}
from where the agent stands.

Forward search fails in a characteristic way. When the shortest route in
latent distance runs into a wall, a closed door or an object that has to be
pushed around, the candidates that reduce the cost fastest are the ones that
lead into the obstacle. Gradient refinement moves them further into this
local optimum, and the agent oscillates in front of the obstacle until the
episode ends (Figure~\ref{fig:method}, right). Motion planning addresses the same
problem by growing a second tree from the goal and connecting the two
\citep{kuffner2000rrtconnect}. Carrying the idea into a learned latent space
raises two questions that a geometric planner does not face. How can a model
propose ways of \emph{arriving} at a goal that it sees only as an embedding?
And how should such plans compete with forward plans when both are judged
by a predictor that is least reliable where the two meet?

We answer both with \Ours, a planner for frozen hierarchical world models
with a forward module, a backward module and one calibrated score. The
forward module is a mixture density policy trained by hindsight
relabelling. It replaces most of the sampling and gradient search with one
batched forward pass. The backward module has two parts, both trained on
trajectories relabelled from their end. A goal-conditioned policy proposes
\emph{backward anchors}, plan endings that arrive at the goal, which are
spliced onto forward prefixes. A reachability head estimates how many steps
separate a predicted state from the goal. It rejects splices whose junction
moves away from the goal and penalises every candidate, forward or
spliced, in proportion to its calibrated excess distance. When no candidate
is separated from the best one by more than the head's calibration error,
the penalty is zero and \Ours{} chooses as the official cost would
(Section~\ref{sec:select}). No component sees a map or retrieves training
states at test time, and the world model is never fine-tuned.

We evaluate \Ours{} on the four benchmarks used to introduce hierarchical
JEPA planners, Push-T, Cube, AntMaze and FourRoom, and on harder variants of
each. All methods in a table share tasks, environment seeds and planner
seeds; each number is the mean over twelve runs (six per difficulty level).
Our findings are:
\begin{itemize}
\setlength\itemsep{1pt}
\item \textbf{Accuracy.} \Ours{} beats every released model with its
official planner in every column of our main comparison. It improves on the
official planner of the same frozen model by $+10.3$ points on Push-T,
$+40.3$ on Cube, $+27.7$ on AntMaze and $+6.0$ on FourRoom, and on the
hardest FourRoom layout from $3.5\%$ to $50.5\%$. It matches or beats the
learned planner WARP on every column except Push-T (Table~\ref{tab:main}).
\item \textbf{Harder tasks.} Across
$21$ difficulty levels on which forward proposals alone leave room for
improvement, adding the backward module wins $731$ paired episodes and
loses $368$. On FourRoom the gain grows with difficulty and reaches $+12.7$
points (Table~\ref{tab:tier}, Figure~\ref{fig:tiers}). The module does
not depend on the planner. Added to WARP, it gains $+7.3$ points on Push-T, the best
result there, and $+6.5$ on FR-H2.
\item \textbf{Efficiency.} \Ours{} uses no more model FLOPs per episode than
the official planner; on AntMaze it uses $63\%$ of them. Its success per unit of
compute is $1.2$--$15.9\times$ higher, and with budgets of up to eight times the default the official planner's
best tested configuration stays $5$--$39$ pp below (Figure~\ref{fig:efficiency}).
\item \textbf{Mechanism.} Ablations separate the two parts of
the backward module. On Cube with goals $28$ steps away the backward policy's plans carry the
gain: removing them lowers success from $68.3\%$ to $60.0\%$, the
forward-only level (Table~\ref{tab:ablation-main}). On FourRoom the reachability head carries it, acting as a critic that
re-ranks forward plans. Removing the head erases the FR-H2 gain, while
removing the backward policy does not. The
module also cuts closed-door stalls on FourRoom from $512$ to $375$ of
$1800$ episodes (Section~\ref{sec:analysis}).
\end{itemize}

\section{Related Work}
\label{sec:related}

\paragraph{Planning with latent world models.}
Model-based agents learn dynamics and act by imagining their consequences,
either by training a policy in imagination
\citep{hafner2023dreamerv3,janner2019mbpo} or by searching over actions at
test time \citep{chua2018pets,hansen2024tdmpc2,schrittwieser2020muzero}.
Joint-embedding predictive architectures predict in a learned
representation rather than in pixels \citep{lecun2022path,assran2023ijepa,
bardes2024vjepa}, and DINO-WM showed that such predictors support
zero-shot planning from images \citep{zhou2024dinowm}. LeWorldModel learns
action-conditioned latent dynamics end to end from pixels
\citep{maes2026lewm}. Hierarchical variants predict at several timescales:
HWM plans at multiple temporal resolutions in a shared latent space
\citep{zhang2026hwm}, and H-JEPA learns a separate predictive space per
level, with slower levels setting goals for faster ones
\citep{sobal2025hjepa,zhang2026hjepa}. All of these planners search
forward from the current state. We keep their models frozen and change
only how plans are proposed and chosen.

\paragraph{Amortised and learned proposals.}
Search in a world model is expensive, which motivates learning to propose
plans. Diffusion planners generate whole trajectories
\citep{janner2022diffuser,chi2023diffusionpolicy}. For frozen JEPA models,
WARP learns a plan generator through frozen rollouts and selects among its
samples by batched scoring \citep{li2026warpjepa}, and CriticJEPA samples
goal-conditioned flow proposals refined by short gradient steps
\citep{liu2026criticjepa}. Our forward proposals belong to this family.
They are a mixture density policy trained by hindsight relabelling
\citep{andrychowicz2017her} that replaces most of the sampling and gradient
search. Unlike these generators, they form only the forward half of a
candidate pool whose other half is generated from the goal.

\paragraph{Learned reachability as a critic.}
Goal-conditioned reinforcement learning has long used learned temporal
distances to judge whether a state can reach a goal. SoRB plans over a graph
of replay states whose edges are weighted by a learned distance
\citep{eysenbach2019sorb}, and LEAP optimises latent subgoals under a
reachability constraint \citep{nasiriany2019leap}. Contrastive and
quasimetric objectives learn such distances directly
\citep{eysenbach2022crl,wang2023qrl}, and HILP embeds states so that
Euclidean distance tracks temporal distance \citep{park2024hilp}.
CriticJEPA uses the frozen world model itself as the critic: it scores
sampled proposals by their predicted cost rather than optimising them
\citep{liu2026criticjepa}. Our reachability head is a temporal-distance
regressor of this kind. It differs in how it enters planning. It verifies
spliced plans and multiplies the official cost by a penalty that is zero until a candidate
lies more than a quarter of the head's held-out RMSE behind the best one (Section~\ref{sec:select});
without this dead zone, FR-Hard success drops by $14$ points.

\paragraph{Searching from the goal.}
Bidirectional search is a classic remedy for the dead ends of forward
search. RRT-Connect grows trees from both start and goal and joins them
\citep{kuffner2000rrtconnect}. In reinforcement learning, backward models
generate trajectories that lead into given states, which improves
model-based policy optimisation \citep{lai2020bmpo}. Latent Backward
Planning recursively predicts subgoals from the goal and reaches them with
a subgoal-conditioned policy \citep{liu2025lbp}. Trajectory optimisation by
collocation treats intermediate states as free variables and enforces
dynamics as a penalty \citep{betts1998survey,kelly2017collocation,
rybkin2021latco}. \Ours{} brings goal-side generation into the
receding-horizon planner of a hierarchical world model. Backward anchors
enter the same candidate pool as forward plans and are spliced onto
forward prefixes, and a calibrated reachability score decides between the
two without a separate controller.

\section{Method}
\label{sec:method}

\Ours{} keeps a hierarchical JEPA world model frozen and changes only how its
planner proposes and ranks plans (Figure~\ref{fig:method},
Algorithm~\ref{alg:foba}).

\subsection{Preliminaries}
\label{sec:prelim}

\textbf{Hierarchical latent model.} Level $\ell\in\{1,\dots,L\}$ has an
encoder, an action space and a predictor with temporal stride $\Delta_\ell$,
\begin{equation}
  z\lvl{\ell} = \Enc\lvl{\ell}(o), \qquad
  \hat z_{k+1} = \Pred\lvl{\ell}(\hat z_k, a_k), \qquad
  a_k \in \mathcal{A}\lvl{\ell},
  \label{eq:model}
\end{equation}
where $\mathcal{A}\lvl{1}$ holds raw control blocks and
$\mathcal{A}\lvl{\ell}$, $\ell>1$, learned macro-actions. Rollouts compose,
$\Pred\lvl{\ell}(z, a_{1:k}) = \Pred\lvl{\ell}\bigl(\Pred\lvl{\ell}(z, a_{1:k-1}), a_k\bigr)$.
All world-model weights stay frozen.

\textbf{Official planner.} Let $g$ denote the task goal, encoded at whichever
level uses it. Level $\ell$ plans toward a target $g\lvl{\ell}$: $g\lvl{L}=g$,
and for $\ell<L$ the subgoal handed down by level $\ell+1$. It solves
\begin{equation}
  a^\star_{1:H_\ell} \in \operatorname*{arg\,min}_{a_{1:H_\ell}}
  \underbrace{\sum_{k \in \mathcal{T}_\ell}
  \bigl\| \Pred\lvl{\ell}\bigl(z_t\lvl{\ell}, a_{1:k}\bigr) - g\lvl{\ell} \bigr\|_2^2}_{\Cost\lvl{\ell}(a_{1:H_\ell})}
  \label{eq:cost}
\end{equation}
by gradient descent from $S_\ell$ Gaussian samples, then executes the first
block of $a^\star$, or hands
$\Pred\lvl{\ell}(z_t\lvl{\ell}, a^\star_1)$ down as $g\lvl{\ell-1}$, and
replans. Every candidate starts at $z_t$, so when the goal lies behind an
obstacle the short-horizon minimisers of \eqref{eq:cost} can all end in the
same dead end.

\textbf{Hindsight supervision.} All learned heads are fit on reward-free
training trajectories $\tau = (o_s, a_s)_{s \ge 0}$ from hindsight triples
\begin{equation}
  \bigl(z_s,\; a_{s:s+\delta},\; z_{s+\delta}\bigr), \qquad
  s \sim \mathcal{U}(\tau), \quad \delta \sim p_\ell(\delta),
  \label{eq:hindsight}
\end{equation}
with time offset $\delta$, offset distribution $p_\ell$ and goal augmentation given in
Appendix~\ref{app:settings}. No head sees test tasks.

\subsection{Forward proposals}
\label{sec:forward}

Each level has a goal-conditioned mixture density policy with $K$ components,
\begin{equation}
  \Fw\lvl{\ell}(a \mid z, g\lvl{\ell}) = \sum_{q=1}^{K} \pi_q\,
  \mathcal{N}\!\bigl(a;\, \mu_q,\, \operatorname{diag} s_q^2\bigr),
  \label{eq:mdn}
\end{equation}
with $(\pi_q, \mu_q, s_q)_{q=1}^{K}$ output by a network of
$(z, g\lvl{\ell})$ and trained on \eqref{eq:hindsight} by
\begin{equation}
  \mathcal{L}_{\mathrm f} =
  -\,\mathbb{E}_{s,\delta}\bigl[\log \Fw\lvl{\ell}\bigl(a_{s:s+H_\ell} \mid z_s, z_{s+\delta}\bigr)\bigr].
  \label{eq:lf}
\end{equation}
One forward pass yields several distinct routes. At the lowest level the
proposals replace gradient descent; the pool
\begin{equation}
  \PoolF = \bigl\{ a^{(i)} \bigr\}_{i=1}^{n_{\mathrm f}} \cup \{\mathbf{0}\},
  \qquad a^{(i)} \sim \Fw\lvl{1}\bigl(\cdot \mid z_t, g\lvl{1}\bigr),
  \label{eq:fpool}
\end{equation}
is scored once by \eqref{eq:cost}, with the zero sequence as fallback. At the
top level they only seed the official solver: with prior
$\mathcal{N}(\bar a, \Sigma)$ and budget $S_L$, its initial set becomes
$\{\bar a\} \cup \mathcal{S}_{\mathrm f} \cup \mathcal{S}_0$ with
\begin{equation}
  \begin{aligned}
  \mathcal{S}_{\mathrm f} &= \bigl\{ a^{(s)} \sim \Fw\lvl{L} \bigr\}_{s \le \rho S_L},\\
  \mathcal{S}_0 &= \bigl\{ a^{(s)} \sim \mathcal{N}(\bar a, \Sigma) \bigr\}_{\rho S_L < s \le S_L},
  \end{aligned}
  \label{eq:seed}
\end{equation}
and its cost, step limit and early stopping are unchanged.

\subsection{The backward module: anchors and reachability}
\label{sec:backward}

We fix one level and drop $\ell$. The two policies are conditioned on the
level's target $\hat g = g\lvl{\ell}$; the reachability head always measures
progress toward the task goal $g$. At the top level $\hat g = g$. $\Cost$ is
the level's official cost.

\textbf{Goal-side generator.} A backward policy $\Bw$, of the form
\eqref{eq:mdn}, learns how a hindsight segment \emph{ends},
\begin{equation}
  \begin{aligned}
  \mathcal{L}_{\mathrm b} &=
  -\,\mathbb{E}_{s,\delta}\bigl[\log \Bw\bigl(u_{s,\delta} \mid z_s, z_{s+\delta}\bigr)\bigr],\\
  u_{s,\delta} &=
  \begin{cases}
    \bigl(a_{s+\delta-1},\, z_{s+\delta-1}\bigr) & \ell = 1,\\[1pt]
    a_{s+\delta-H_{\mathrm b}:s+\delta} & \ell = L,
  \end{cases}
  \end{aligned}
  \label{eq:lb}
\end{equation}
with $H_{\mathrm b}=1$ at the lowest level. At test time it proposes $Q$
anchors,
\begin{equation}
  \begin{cases}
    \bigl(a^{\mathrm b}_j,\, y_j\bigr) \sim \Bw\bigl(\cdot \mid z_t, \hat g\bigr) & \ell = 1,\\[1pt]
    a^{\mathrm b}_j \sim \Bw\bigl(\cdot \mid z_t, \hat g\bigr) & \ell = L,
  \end{cases}
  \qquad j = 1,\dots,Q .
  \label{eq:anchor}
\end{equation}

\textbf{Splicing.} With $P$ prefixes $a^{(i)}_{1:m} \sim \Fw(\cdot \mid z_t, \hat g)$,
$m = H - H_{\mathrm b}$, every prefix--anchor pair gives a candidate and a
matching error,
\begin{align}
  c_{ij} &= a^{(i)}_{1:m} \concat a^{\mathrm b}_j ,
  \label{eq:concat}\\
  e_{ij} &=
  \begin{cases}
    \bigl\| \Pred(z_t, a^{(i)}_{1:m}) - y_j \bigr\|_2^2 & \ell = 1,\\[1pt]
    \Cost(c_{ij}) & \ell = L,
  \end{cases}
  \label{eq:splice}
\end{align}
and the $M$ pairs with the smallest error form
$\PoolB = \{ c_{ij} : (i,j) \in \operatorname{arg\,min}^{M}_{(i,j)} e_{ij} \}$.
They are \emph{appended}: the planner searches
$\Pool = \PoolF \cup \PoolB$ and drops no forward candidate.

\textbf{Reachability head.} A head $\db(x, g)$ predicts the number of
planning steps from $x$ to $g$, with a loss $\lambda$ on step counts. Its
calibration error $\sigma$ is the RMSE on held-out \emph{training}
episodes $\mathcal{D}_{\mathrm{ho}}$, computed once per model:
\begin{align}
  \mathcal{L}_{d} &= \mathbb{E}_{s,\delta}\bigl[\lambda\bigl(\db(z_s, z_{s+\delta}),\, \delta\bigr)\bigr],
  \label{eq:ld}\\
  \sigma^2 &= \mathbb{E}_{\mathcal{D}_{\mathrm{ho}}}\bigl[\bigl(\db(z_s, z_{s+\delta}) - \delta\bigr)^2\bigr].
  \label{eq:calib}
\end{align}

\textbf{Verification.} Each splice is checked at its junction $w_{ij}$,
where the backward part takes over, and must approach the task goal:
\begin{equation}
  \db\bigl(w_{ij}, g\bigr) < \db\bigl(z_t, g\bigr),
  \quad
  w_{ij} =
  \begin{cases}
    y_j & \ell = 1,\\[1pt]
    \Pred(z_t, a^{(i)}_{1:m}) & \ell = L,
  \end{cases}
  \label{eq:verify}
\end{equation}
the predecessor from $\Bw$ at the lowest level and the end of the forward
prefix at the top.
The verified pool $\Pool_{\checkmark} \subseteq \Pool$ keeps $\PoolF$ and
the splices that satisfy \eqref{eq:verify}.

\subsection{Calibrated unified selection}
\label{sec:select}

The latent cost \eqref{eq:cost} can rank two states on opposite sides of a
door alike although their remaining step counts differ. $\db$ measures the
latter but is noisy, so a candidate is penalised only when $\db$ places it
more than $\kappa\sigma$ (a quarter of the held-out RMSE) further from the
goal than the best candidate. Let $x_c$ be the state a candidate commits to
(its endpoint at the lowest level, its first predicted state at the top),
$\dmin = \min_{c \in \Pool} \db(x_c, g)$, taken over the whole pool before
verification, and
\begin{align}
  \pen(c) &= \Bigl[\, \frac{\db(x_c, g) - \dmin}{\sigma} - \kappa \Bigr]_{+},
  \label{eq:pen}\\
  \score(c) &= \Cost(c)\,\bigl(1 + \gamma\, \pen(c)\bigr),
  \label{eq:score}\\
  c^\star &= \operatorname*{arg\,min}_{c \in \Pool_{\checkmark}} \score(c).
  \label{eq:cstar}
\end{align}

\begin{proposition}
\label{prop:select}
Let $\Cost > 0$ on $\Pool_{\checkmark}$. Then:
\begin{enumerate}[leftmargin=1.4em,itemsep=0pt,topsep=2pt]
\item[(i)] \emph{Units.} Measuring steps in units $\alpha>0$
  ($\db \mapsto \alpha\db$, $\delta \mapsto \alpha \delta$) leaves $\pen$ unchanged.
\item[(ii)] \emph{Dead zone.} If
  $\max_{c} \db(x_c, g) - \dmin \le \kappa\sigma$, then
  \begin{equation}
    c^\star = \operatorname*{arg\,min}_{c \in \Pool_{\checkmark}} \Cost(c).
    \label{eq:deadzone}
  \end{equation}
\item[(iii)] \emph{Limits.} $\gamma=0$ recovers \eqref{eq:deadzone}. If
  $\Pool_0 = \{c \in \Pool_{\checkmark} : \pen(c)=0\} \neq \emptyset$, then
  for all sufficiently large $\gamma$,
  $c^\star = \operatorname{arg\,min}_{c \in \Pool_0} \Cost(c)$.
\item[(iv)] \emph{Veto.} $c'$ beats a candidate $c$ with $\pen(c)=0$ iff
  $\Cost(c') < \Cost(c)\,/\,(1 + \gamma\,\pen(c'))$.
\end{enumerate}
\end{proposition}
\begin{proof}[Proof sketch]
(i) By \eqref{eq:calib}, $\sigma \mapsto \alpha\sigma$, so the ratio in
\eqref{eq:pen} is invariant. (ii) The premise gives $\pen \equiv 0$, hence
$\score = \Cost$. (iii) Candidates in $\Pool_0$ keep $\score=\Cost$, while
$\score(c) \ge \gamma\,\Cost(c)\,\pen(c) \to \infty$ for every other $c$, since
$\Pool_{\checkmark}$ is finite and $\Cost>0$. (iv) Substitute $\pen(c)=0$ in
\eqref{eq:score}.
\end{proof}

By (i), one $\kappa$ serves every environment ($\kappa=0.25$ throughout).
By (ii), easy decisions are left to the official rule. By (iv), a candidate
that $\db$ places more than $\kappa\sigma$ further from the goal than the
best one must be cheaper by the factor $1+\gamma\,\pen$ to win. Because
$\dmin$ is taken before verification, a rejected splice can tighten the
penalties of the others but is never selected itself. Anchors thus change a decision only by
offering a verified, cheaper plan or by vetoing such forward plans.

\begin{algorithm}[t]
  \caption{One replanning step of \Ours{} at one level}
  \label{alg:foba}
  \begin{algorithmic}[1]
    \REQUIRE frozen $\Pred$; policies $\Fw, \Bw$; head $\db$; calibration $\sigma$; state $z_t$; level target $\hat g$; task goal $g$
    \STATE $\PoolF \gets$ Eq.~\eqref{eq:fpool} at the lowest level, solver seeded by Eq.~\eqref{eq:seed} at the top
    \STATE draw prefixes $a^{(i)}_{1:m} \sim \Fw(\cdot \mid z_t, \hat g)$ and anchors $j=1..Q$ from $\Bw(\cdot \mid z_t, \hat g)$ \hfill\COMMENT{Eq.~\eqref{eq:anchor}}
    \STATE $\PoolB \gets$ the $M$ splices $c_{ij}$ with smallest $e_{ij}$; $\Pool \gets \PoolF \cup \PoolB$ \hfill\COMMENT{Eq.~\eqref{eq:splice}}
    \STATE roll out all $c \in \Pool$ with $\Pred$; $\dmin \gets \min_{c \in \Pool} \db(x_c, g)$ \hfill\COMMENT{before verification}
    \STATE $\Pool_{\checkmark} \gets \PoolF \cup \{c_{ij} \in \PoolB$ satisfying Eq.~\eqref{eq:verify}$\}$
    \STATE $c^\star \gets \arg\min_{c \in \Pool_{\checkmark}} \Cost(c)\,(1 + \gamma\,\pen(c))$ \hfill\COMMENT{Eqs.~\eqref{eq:pen}--\eqref{eq:cstar}}
    \STATE execute the first block of $c^\star$, or pass its first state down as the subgoal
  \end{algorithmic}
\end{algorithm}

\subsection{Where the backward module acts, and what it costs}
\label{sec:practical}

The module attaches at one level per environment: the lowest, where $\Bw$
proposes the last control block before a subgoal, or the top, where it
proposes the final macro-actions before the goal and the $M$ splices are
appended after the official solver stops. The level, $M$ and $\gamma$ are
the only per-environment choices of the backward module; $n_{\mathrm f}$
and $\rho$ those of the forward module (Appendix~\ref{app:settings}).
The structure, calibration and $\kappa$ are shared. At test time the
planner sees only the current observation and the goal, as the official
baseline does. The module adds one batched call of $\Fw$, $\Bw$ and $\db$
and the rollouts of \eqref{eq:splice}; all are forward passes, and no
gradient step is added (FLOPs in Appendix~\ref{app:efficiency}).

\textbf{Nesting.} Splices are only appended and the score equals the
official cost inside the dead zone (Proposition~\ref{prop:select}(ii)), so
the planners form a chain: $M=0$ with $\gamma=0$ is forward proposals
alone, $M=0$ keeps only the reachability critic, $\gamma=0$ keeps only the
anchors, and the full module uses both. The ablations of
Section~\ref{sec:ablation} remove one link of this chain at a time.

\section{Experiments}
\label{sec:experiments}
\begin{table*}[t]
\centering
\caption{\textbf{Success rate (\%) on standard and hard tasks.} Mean $\pm$ SD
over twelve runs (600 paired episodes). Top: every released checkpoint of
LeWM, H-JEPA and HWM with its official planner and configuration. Middle:
planners on the frozen backbone of \Ours{}; $^{\ast}$\,marks that backbone,
whose entry and Official GD are the same runs (on AntMaze, Official GD and
\Ours{} use H-JEPA L4 with three active levels, not the released full-depth
setting). WARP + \Ours{} backward adds our backward module to WARP's
candidates (Sec.~\ref{sec:main}). Bold marks the highest mean success rate
among the methods shown in each column.
Full statistics: Appendix~\ref{app:results}.}
\label{tab:main}
\small
\setlength{\tabcolsep}{5pt}

\begin{tabular}{@{}lccccccc@{}}
\toprule
 & \multicolumn{4}{c}{Standard tasks} & \multicolumn{3}{c}{Hard tasks} \\
\cmidrule(lr){2-5}\cmidrule(l){6-8}
Planner & Push-T & Cube & AntMaze & FourRoom & FR-Hard & FR-H2 & Cube, low budget \\
\midrule
\multicolumn{8}{@{}l}{\textit{Released world models, official planner}} \\
LeWM (flat) & $40.2{\scriptstyle\pm5.1}$ & $26.8{\scriptstyle\pm4.9}$ & $19.2{\scriptstyle\pm3.7}$ & $42.2{\scriptstyle\pm15.8}$ & $\phantom{0}0.0{\scriptstyle\pm0.0}$ & $\phantom{0}0.0{\scriptstyle\pm0.0}$ & $17.5{\scriptstyle\pm5.3}$ \\
H-JEPA L2 & $42.0{\scriptstyle\pm5.2}$ & $42.8{\scriptstyle\pm9.0}$ & $40.0{\scriptstyle\pm5.6}$ & $81.3{\scriptstyle\pm10.0}$ & $\phantom{0}3.3{\scriptstyle\pm1.8}$ & $\phantom{0}0.0{\scriptstyle\pm0.0}$ & $43.2{\scriptstyle\pm3.9}$ \\
H-JEPA L3 & $11.5{\scriptstyle\pm3.7}$ & $51.2{\scriptstyle\pm6.7}$ & $69.0{\scriptstyle\pm5.6}$ & $94.0{\scriptstyle\pm2.8}$\rlap{$^{\ast}$} & $55.0{\scriptstyle\pm5.9}$\rlap{$^{\ast}$} & $\phantom{0}3.5{\scriptstyle\pm2.6}$\rlap{$^{\ast}$} & $52.2{\scriptstyle\pm7.6}$ \\
H-JEPA L4 & $\phantom{0}0.3{\scriptstyle\pm0.8}$ & $54.0{\scriptstyle\pm5.8}$ & $57.2{\scriptstyle\pm5.9}$ & $84.2{\scriptstyle\pm7.0}$ & $43.2{\scriptstyle\pm15.5}$ & $27.7{\scriptstyle\pm10.6}$ & $49.2{\scriptstyle\pm7.3}$ \\
HWM L2 & $47.3{\scriptstyle\pm5.7}$\rlap{$^{\ast}$} & $53.8{\scriptstyle\pm7.4}$ & $30.5{\scriptstyle\pm6.0}$ & $70.2{\scriptstyle\pm6.8}$ & $\phantom{0}1.2{\scriptstyle\pm1.0}$ & $\phantom{0}0.0{\scriptstyle\pm0.0}$ & $48.2{\scriptstyle\pm7.0}$ \\
HWM L3 & $\phantom{0}7.3{\scriptstyle\pm3.7}$ & $56.5{\scriptstyle\pm3.9}$\rlap{$^{\ast}$} & $32.2{\scriptstyle\pm5.0}$ & $97.2{\scriptstyle\pm2.5}$ & $23.5{\scriptstyle\pm5.3}$ & $\phantom{0}0.0{\scriptstyle\pm0.0}$ & $47.5{\scriptstyle\pm7.9}$\rlap{$^{\ast}$} \\
HWM L4 & $\phantom{0}0.2{\scriptstyle\pm0.6}$ & $35.5{\scriptstyle\pm9.8}$ & $17.7{\scriptstyle\pm4.2}$ & $92.7{\scriptstyle\pm6.2}$ & $53.8{\scriptstyle\pm8.8}$ & $11.2{\scriptstyle\pm6.5}$ & $35.8{\scriptstyle\pm8.2}$ \\
\midrule
\multicolumn{8}{@{}l}{\textit{Planners on \textup{\Ours{}}'s backbone}} \\
Official GD & $47.3{\scriptstyle\pm5.7}$ & $56.5{\scriptstyle\pm3.9}$ & $68.7{\scriptstyle\pm6.1}$ & $94.0{\scriptstyle\pm2.8}$ & $55.0{\scriptstyle\pm5.9}$ & $\phantom{0}3.5{\scriptstyle\pm2.6}$ & $47.5{\scriptstyle\pm7.9}$ \\
WARP & $62.0{\scriptstyle\pm4.6}$ & $81.2{\scriptstyle\pm6.2}$ & $84.2{\scriptstyle\pm3.9}$ & $\mathbf{100.0}{\scriptstyle\pm0.0}$ & $92.0{\scriptstyle\pm4.5}$ & $28.7{\scriptstyle\pm3.6}$ & $80.5{\scriptstyle\pm7.2}$ \\
WARP + \Ours{} backward & $\mathbf{69.3}{\scriptstyle\pm5.1}$ & $81.7{\scriptstyle\pm6.0}$ & $84.0{\scriptstyle\pm5.8}$ & $\mathbf{100.0}{\scriptstyle\pm0.0}$ & $94.0{\scriptstyle\pm3.0}$ & $35.2{\scriptstyle\pm7.9}$ & $80.7{\scriptstyle\pm7.4}$ \\
\midrule
\Ours{} & $57.7{\scriptstyle\pm4.3}$ & $\mathbf{96.8}{\scriptstyle\pm2.0}$ & $\mathbf{96.3}{\scriptstyle\pm3.1}$ & $\mathbf{100.0}{\scriptstyle\pm0.0}$ & $\mathbf{95.8}{\scriptstyle\pm2.8}$ & $\mathbf{50.5}{\scriptstyle\pm7.2}$ & $\mathbf{93.8}{\scriptstyle\pm2.8}$ \\
\quad $\Delta$ vs.\ Official GD & $+10.3$ & $+40.3$ & $+27.7$ & $+6.0$ & $+40.8$ & $+47.0$ & $+46.3$ \\
\bottomrule
\end{tabular}
\end{table*}

\subsection{Setup}
\label{sec:setup}

\textbf{Benchmarks and models.} We use the four goal-reaching benchmarks and
the released checkpoints of the hierarchical JEPA planners
\citep{zhang2026hwm,zhang2026hjepa}: Push-T (pushing a T-shaped block to a
target pose), Cube (single-cube manipulation), AntMaze (quadruped
navigation) and FourRoom (point navigation through doors). For each
benchmark \Ours{} plans in one released model, fixed before \Ours{} was
developed: HWM for Push-T and Cube, H-JEPA for AntMaze and FourRoom. Tasks,
episode budget and success criterion follow the official release. Harder
variants come from the official task generator: FourRoom layouts with longer
detours (FR-Hard, FR-H2), longer AntMaze routes, larger Cube and Push-T goal
offsets, and Cube with eight planning samples (Appendix~\ref{app:difficulty}).

\textbf{Baselines.} We compare against every released checkpoint of the
hierarchical JEPA world models H-JEPA and HWM at two, three and four levels,
and the flat LeWorldModel \citep{maes2026lewm}, each with its official
gradient-based planner and released configuration. On the same frozen
backbone as \Ours{} we further run the official planner (\emph{Official
GD}), the amortised plan generator WARP \citep{li2026warpjepa} from its
public code (Appendix~\ref{app:warp}), and a sampling-based CEM planner whose compute is
matched to Official GD (Appendix~\ref{app:cem}). \Ours{}'s settings were chosen on the benchmark
tasks, which have no validation split (Appendix~\ref{app:limits}).

\textbf{Protocol.} Every run evaluates 50 tasks. Tables~\ref{tab:main} and
\ref{tab:ablation} use three environment seeds (42, 43, 44) with four planner
seeds each, i.e.\ twelve runs and 600 paired episodes per cell; the
difficulty sweep uses six runs per level. All methods in a table share
tasks, seeds and rounds. We report mean $\pm$ standard deviation
across runs, and test \Ours{} against each comparator with a one-sided exact
sign test on paired episodes, corrected with Holm's method within each
table (each column for Table~\ref{tab:main}) \citep{holm1979simple}.
Task-level tests are in Appendix~\ref{app:stats}, hyperparameters in
Appendix~\ref{app:settings}.

\subsection{Main results}
\label{sec:main}

On the frozen model it was built for, \Ours{} improves on the official planner in every
column, by $+6.0$ to $+47.0$ points, most where the official planner is
weakest (AntMaze, Cube and the FourRoom layouts with long detours). In every
column the best released model stays $2.8$ to $41.7$ points below \Ours{}.
\Ours{} leads WARP, a learned plan generator on the same backbone, by
$15.7$ points on Cube, $12.2$ on AntMaze and $21.8$ on FR-H2, ties it on FourRoom and trails
it on Push-T ($57.7$ vs.\ $62.0$). With only eight samples per level,
Cube success of the official planner drops to $47.5\%$, while \Ours{}
keeps $93.8\%$.

\textbf{Backward module on WARP.} The backward module does not depend on the
planner. Added to WARP's
candidates with fixed backward settings and no tuning for WARP (Appendix~\ref{app:warp}),
it lifts WARP from $62.0\%$ to $69.3\%$ on Push-T (W/L $68/24$, Holm
$p=1{\times}10^{-5}$), the best Push-T result, from $28.7\%$ to $35.2\%$ on
FR-H2 ($61/22$, $p=3{\times}10^{-5}$) and from $92.0\%$ to $94.0\%$ on
FR-Hard ($18/6$, $p=0.023$); on Cube and AntMaze it changes little
($81.2\to81.7$ and $84.2\to84.0$). Clustered by task, the
Push-T and FR-H2 gains give Holm $p=0.08$.

\providecommand{\tabnote}[1]{\par\smallskip\parbox{\linewidth}{\footnotesize #1}}

\begin{table*}[t]
\centering
\caption{\textbf{What backward anchors add, by difficulty.} Success (\%) of
Official GD (GD), \Ours{} with forward proposals only (Fwd.), and the full
\Ours{} on every difficulty level where forward only stays below 95\%,
ordered by forward-only success. Levels are goal offsets in steps (AntMaze:
start--goal distance band). Six runs (300 paired tasks) per level.
$\Delta$ is the gain of the full planner over forward only in points, with
paired wins/losses; $p$ is the one-sided sign test, Holm-corrected across
all 23 levels (pooled rows: uncorrected). Ceiling levels and SDs are in
Appendix~\ref{app:difficulty}.}
\label{tab:tier}
\small
\setlength{\tabcolsep}{3.2pt}
\begin{tabular}{@{}l rrr r@{\hspace{2pt}}l c@{\hspace{16pt}}l rrr r@{\hspace{2pt}}l c@{}}
\toprule
Level & GD & Fwd. & \Ours{} & \multicolumn{2}{c}{$\Delta$ (W/L)} & $p$ &
Level & GD & Fwd. & \Ours{} & \multicolumn{2}{c}{$\Delta$ (W/L)} & $p$ \\
\midrule
\multicolumn{7}{@{}l}{\textbf{FourRoom}\enspace{\scriptsize\itshape goal offset (steps)}} & \multicolumn{7}{@{}l}{\textbf{AntMaze}\enspace{\scriptsize\itshape distance band}} \\
\quad 95 & 34.7 & 89.7 & \textbf{91.0} & $+1.3$ & {\scriptsize(10/6)} & {\scriptsize 1} & \quad 4 & 39.7 & 89.7 & \textbf{90.0} & $+0.3$ & {\scriptsize(23/22)} & {\scriptsize 1} \\
\quad 100 & 19.3 & 83.3 & \textbf{87.3} & $+4.0$ & {\scriptsize(17/5)} & {\scriptsize $0.11$} & \quad 5 & 22.3 & \textbf{88.3} & 87.0 & $-1.3$ & {\scriptsize(25/29)} & {\scriptsize 1} \\
\quad 105 & 9.7 & 61.7 & \textbf{70.7} & $+9.0$ & {\scriptsize(34/7)} & {\scriptsize $2.7{\times}10^{-4}$} & \quad 5\textendash6 & 14.7 & 83.7 & \textbf{88.0} & $+4.3$ & {\scriptsize(29/16)} & {\scriptsize $0.40$} \\
\quad 110 & 3.0 & 38.3 & \textbf{51.0} & $+12.7$ & {\scriptsize(46/8)} & {\scriptsize $1.6{\times}10^{-6}$} & \quad 6 & 3.0 & 64.7 & \textbf{69.3} & $+4.7$ & {\scriptsize(57/43)} & {\scriptsize $0.83$} \\
\quad 115 & 1.0 & 10.7 & \textbf{21.3} & $+10.7$ & {\scriptsize(37/5)} & {\scriptsize $4.9{\times}10^{-6}$} & \quad\textit{Pooled} & 19.9 & 81.6 & \textbf{83.6} & $+2.0$ & {\scriptsize(134/110)} & {\scriptsize $0.070$} \\
\quad\textit{Pooled} & 13.5 & 56.7 & \textbf{64.3} & $+7.5$ & {\scriptsize(144/31)} & {\scriptsize $6.5{\times}10^{-19}$} & \multicolumn{7}{@{}l}{\textbf{Push-T}\enspace{\scriptsize\itshape goal offset (steps)}} \\
\multicolumn{7}{@{}l}{\textbf{Cube}\enspace{\scriptsize\itshape goal offset (steps)}} & \quad 40 & 30.3 & 38.7 & \textbf{51.0} & $+12.3$ & {\scriptsize(67/30)} & {\scriptsize $0.0021$} \\
\quad 24 & 29.7 & 93.0 & \textbf{93.3} & $+0.3$ & {\scriptsize(3/2)} & {\scriptsize 1} & \quad 50 & 24.3 & 34.0 & \textbf{42.0} & $+8.0$ & {\scriptsize(47/23)} & {\scriptsize $0.039$} \\
\quad 26 & 19.0 & 79.0 & \textbf{84.7} & $+5.7$ & {\scriptsize(20/3)} & {\scriptsize $0.0044$} & \quad 60 & 18.0 & 30.0 & \textbf{39.0} & $+9.0$ & {\scriptsize(47/20)} & {\scriptsize $0.010$} \\
\quad 28 & 14.3 & 59.7 & \textbf{68.3} & $+8.7$ & {\scriptsize(36/10)} & {\scriptsize $0.0016$} & \quad 68 & 16.0 & 20.0 & \textbf{25.7} & $+5.7$ & {\scriptsize(44/27)} & {\scriptsize $0.34$} \\
\quad 30 & 7.7 & 40.7 & \textbf{48.7} & $+8.0$ & {\scriptsize(38/14)} & {\scriptsize $0.010$} & \quad 82 & 17.7 & 19.0 & \textbf{28.3} & $+9.3$ & {\scriptsize(52/24)} & {\scriptsize $0.013$} \\
\quad 32 & 2.0 & 23.7 & \textbf{27.0} & $+3.3$ & {\scriptsize(28/18)} & {\scriptsize $0.83$} & \quad 75 & 11.3 & 18.3 & \textbf{19.0} & $+0.7$ & {\scriptsize(34/32)} & {\scriptsize 1} \\
\quad\textit{Pooled} & 14.5 & 59.2 & \textbf{64.4} & $+5.2$ & {\scriptsize(125/47)} & {\scriptsize $1.2{\times}10^{-9}$} & \quad 90 & 11.7 & 13.7 & \textbf{18.0} & $+4.3$ & {\scriptsize(37/24)} & {\scriptsize $0.62$} \\
 &  &  &  &  &  &  & \quad\textit{Pooled} & 18.5 & 24.8 & \textbf{31.9} & $+7.0$ & {\scriptsize(328/180)} & {\scriptsize $2.6{\times}10^{-11}$} \\
\bottomrule
\end{tabular}
\end{table*}

\begin{figure*}[t]
\centering
\includegraphics[width=\textwidth]{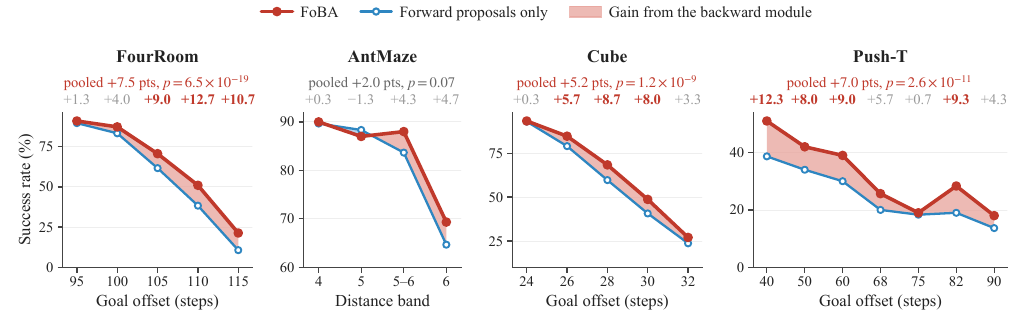}
\caption{\textbf{Gain of the backward module by difficulty level.} Success
of \Ours{} with forward proposals only (blue) and the full \Ours{} (red) on
the levels of Table~\ref{tab:tier}, six runs per level; the red area is the
gain from the backward module (splicing and scoring together;
Table~\ref{tab:ablation-main} separates them). Numbers above
each level give the gain in points (bold red: Holm $p<0.05$); the line
under each title gives the pooled gain and its sign test.}
\label{fig:tiers}
\end{figure*}

\subsection{What the backward module adds}
\label{sec:ablation}

\textbf{Difficulty sweep.} On the standard tasks, forward proposals alone solve $52.5\%$ of
Push-T, $96.8\%$ of Cube, $94.5\%$ of AntMaze and $100\%$ of FourRoom tasks.
The module adds most on Push-T ($52.5\to57.7$, W/L $103/72$); near the
ceiling of the other three it changes little (Appendix~\ref{app:ablation}). Table~\ref{tab:tier} and
Figure~\ref{fig:tiers} sweep task difficulty. Across the $21$ levels on
which forward proposals alone stay below $95\%$, the module wins $731$
paired episodes and loses $368$. The pooled gain is significant on FourRoom ($+7.5$
points, $p=7{\times}10^{-19}$), Cube ($+5.2$, $p=1.2{\times}10^{-9}$) and Push-T
($+7.0$, $p=3{\times}10^{-11}$). On AntMaze it is $+2.0$ points ($p=0.07$),
concentrated on the two longest routes. On FourRoom the gain grows with
difficulty, from $+1.3$ on the easiest level to $+12.7$ and $+10.7$ on the
two hardest. A weighted regression of the gain on the forward-only failure
rate gives $+1.4$ points per $10$ points of failure on FourRoom
($p=0.017$; all environments in Appendix~\ref{app:difficulty}).

\begin{table*}[t]
\centering
\caption{\textbf{Which part of the backward module does the work.} Success
(\%) when one part of \Ours{} is removed, with the paired episodes that the
full planner wins/loses against each variant ($^\dagger$\,Holm-corrected
$p<0.05$, one-sided sign test). Left: hard tasks, twelve runs. Right:
difficulty levels, six runs (FR: FourRoom; numbers are goal offsets in
steps). Removing the backward policy ($M{=}0$) keeps the reachability
penalty; removing the penalty ($\gamma{=}0$) keeps the spliced plans. The
dead-zone ablation is reported in Appendix~\ref{app:ablation}.}
\label{tab:ablation-main}
\small
\setlength{\tabcolsep}{0pt}
\newcommand{\wl}[1]{{\scriptsize\,(#1)}}
\newcommand{\sig}{\rlap{$^\dagger$}}
\begin{tabular*}{\textwidth}{@{\extracolsep{\fill}}l
  r@{\extracolsep{0pt}}l@{\extracolsep{\fill}} r@{\extracolsep{0pt}}l@{\extracolsep{\fill}}
  r@{\extracolsep{0pt}}l@{\extracolsep{\fill}} r@{\extracolsep{0pt}}l@{\extracolsep{\fill}}
  r@{\extracolsep{0pt}}l@{\extracolsep{\fill}} r@{\extracolsep{0pt}}l@{\extracolsep{\fill}}
  r@{\extracolsep{0pt}}l@{\hspace{4pt}}}
\toprule
& \multicolumn{4}{c}{Hard tasks (12 runs)} & \multicolumn{10}{c}{Difficulty levels (6 runs)} \\
\cmidrule(lr){2-5}\cmidrule(l){6-15}
Variant & \multicolumn{2}{c}{FR-Hard} & \multicolumn{2}{c}{FR-H2}
  & \multicolumn{2}{c}{FR 105} & \multicolumn{2}{c}{FR 115} & \multicolumn{2}{c}{Push-T 40}
  & \multicolumn{2}{c}{Cube 28} & \multicolumn{2}{c}{Cube 30} \\
\midrule
\Ours{}
  & $95.8$ & & $\mathbf{50.5}$ &
  & $\mathbf{70.7}$ & & $\mathbf{21.3}$ &
  & $\mathbf{51.0}$ & & $\mathbf{68.3}$ & & $\mathbf{48.7}$ & \\
\midrule
$-$ backward module
  & $96.0$ & \wl{7/8} & $37.2$ & \wl{95/15}\sig
  & $61.7$ & \wl{34/7}\sig & $10.7$ & \wl{37/5}\sig
  & $38.7$ & \wl{67/30}\sig & $59.7$ & \wl{36/10}\sig & $40.7$ & \wl{38/14}\sig \\
$-$ policy $\Bw$ ($M{=}0$)
  & $96.0$ & \wl{1/2} & $50.2$ & \wl{4/2}
  & $70.3$ & \wl{1/0} & $21.3$ & \wl{0/0}
  & $48.7$ & \wl{37/30} & $60.0$ & \wl{36/11}\sig & $41.7$ & \wl{37/16}\sig \\
$-$ penalty ($\gamma{=}0$)
  & $95.7$ & \wl{7/6} & $37.3$ & \wl{94/15}\sig
  & $61.7$ & \wl{34/7}\sig & $10.7$ & \wl{37/5}\sig
  & $40.7$ & \wl{59/28}\sig & $68.0$ & \wl{1/0} & $46.0$ & \wl{8/0}\sig \\
\bottomrule
\end{tabular*}
\end{table*}

\textbf{Components.} Table~\ref{tab:ablation-main} removes one part of the
backward module at a time. On FourRoom, where the module acts at the top level, the reachability
penalty accounts for the entire gain. Without it, success on FR-H2 and on the
105- and 115-step levels falls to the forward-only value, while
removing the backward policy changes nothing. On Cube (lowest level) the
reverse holds: without the backward policy, success drops to the forward-only value ($68.3\to60.0$ and $48.7\to41.7$), while
removing the penalty costs little. Push-T sits in between, with most of
its gain coming from the penalty ($51.0\to40.7$). Without the dead zone, the penalty overrides the official
cost among equally reachable candidates, and FR-Hard success falls
from $95.8\%$ to $81.8\%$ ($94$ wins, $10$ losses).

\begin{figure*}[t]
\centering
\includegraphics[width=\textwidth]{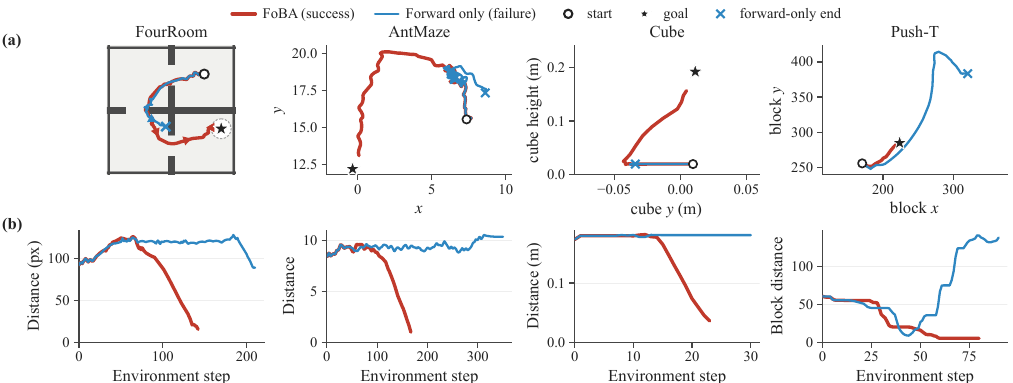}
\caption{\textbf{Same task, same backbone, with and without the backward
module.} One paired episode per benchmark in which forward proposals alone
fail (blue) and \Ours{} succeeds (red). (a) Trajectories from the start
($\circ$) to the goal ($\star$). (b) Distance to the goal over environment
steps. On FourRoom the \Ours{} route first moves away from the goal to pass
the wall. $\times$: end of the forward-only episode.}
\label{fig:qualitative}
\end{figure*}

\subsection{Efficiency}
\label{sec:efficiency}

In model FLOPs per episode (Section~\ref{sec:practical}), \Ours{} spends the same compute as the official planner on
Push-T and Cube, and $1.6\times$, $1.2\times$ and $1.1\times$ less on
AntMaze, FR-Hard and FR-H2 (Table~\ref{tab:efficiency}). Success per unit
of compute is thus $1.2$--$2.2\times$ higher, and $15.9\times$ on FR-H2.

\begin{figure}[!t]
\centering
\includegraphics[width=\columnwidth]{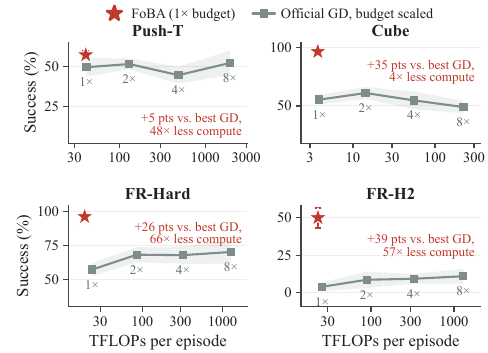}
\caption{\textbf{Scaling the official planner's budget does not reach
\Ours{}.} Success against TFLOPs per episode. Grey: Official GD at
$1\times$--$8\times$ budget ($\pm1$ SD); red star: \Ours{}; six runs per point.}
\label{fig:efficiency}
\end{figure}

\textbf{More search does not close the gap.} Figure~\ref{fig:efficiency}
scales the official planner's search budget up to eightfold. Its success
saturates far below \Ours{}: at its best budget it stays $5$, $35$, $26$
and $39$ points behind on Push-T, Cube, FR-Hard and FR-H2 while spending
$48\times$, $4\times$, $66\times$ and $57\times$ more compute. The failures
of forward search are therefore not a matter of budget. The amortised
generator WARP needs far fewer FLOPs than either search planner ($0.02$--$0.30$
TFLOPs per episode on the four tasks of Section~\ref{sec:main}, against
$3.7$--$40.7$ for \Ours{}), and the backward module adds little to it
(at most $0.78$).

\section{How the Backward Module Helps}
\label{sec:analysis}

Rescue counts below use the headroom levels of Table~\ref{tab:tier}; rates,
stalls and arrival times pool all levels (Appendix~\ref{app:mechanism}).

\paragraph{Rescues.}
On every environment the module rescues more episodes than it changes the
other way: $144$ against $31$ on FourRoom, $125$ against $47$ on Cube,
$328$ against $180$ on Push-T and $134$ against $110$ on AntMaze (pooled rows
of Table~\ref{tab:tier}). It recovers $22.3\%$ of forward-only failures on
FourRoom (95\% CI $[18.3,26.3]$), $20.4\%$ on Cube, $20.8\%$ on Push-T and
$61.1\%$ on AntMaze (Table~\ref{tab:probes}).
On FourRoom, episodes in which the agent stalls at a closed door drop from $512$ to
$375$ out of $1800$, a reduction of $7.6$ points (CI $[5.8,9.6]$;
Table~\ref{tab:probes-stalls}). Figure~\ref{fig:qualitative} shows such
episodes on every benchmark.

\paragraph{Earlier arrival.}
On episodes solved both with and without the module, \Ours{} reaches the
goal $23.4$ steps earlier on AntMaze (CI $[18.0,28.5]$), $6.6$ steps earlier
on FourRoom ($[5.2,7.8]$) and $1.0$ step earlier on Cube ($[0.8,1.1]$;
Table~\ref{tab:probes-steps}). On the standard Push-T tasks, the difference
is $-0.3$ steps ($[-1.3,0.6]$).

\paragraph{Plans at the lowest level, a critic at the top.}
At the lowest level (Cube, Push-T), the executed plan is a
backward splice in $58.4\%$ of replanning steps on Cube and $23.5\%$ on
Push-T. At the top level (FourRoom, AntMaze), splices are executed in only
$0.2\%$ and $0.5\%$ of decisions, and on FourRoom the gain comes from the
penalty of Eq.~\eqref{eq:score} (Table~\ref{tab:ablation-main}). The penalty is positive in more than $99\%$
of top-level decisions (Appendix~\ref{app:mechanism}). It re-ranks the
forward candidates so that a subgoal close to the goal in embedding
distance, but separated from it by a wall, loses to one that is reachable.

\section{Conclusion}
\label{sec:conclusion}

A frozen hierarchical world model plans better when a goal-side model
takes part in the search. Forward proposals make search cheap; the backward module
repairs failures forward search cannot escape, with plans of its own at the
lowest level and a calibrated reachability critic at the top. \Ours{}
beats every released model with its official planner, by up to $47$ pp at
no more compute. The module reads only the frozen model, the state and the
goal, so it can be attached to other latent planners and to world models
of real robots.

\textbf{Limitations.} The level, $M$ and $\gamma$ of the backward module
were selected on benchmark tasks without a validation split
(Appendix~\ref{app:limits}). All results are in simulation.

\clearpage
\twocolumn %
\phantomsection
\label{page:post-body}
\section*{Impact Statement}
This work studies visual planning in simulated navigation and manipulation.
Its evaluation measures task success and planning cost in those benchmarks.

\bibliographystyle{icml2026}
\bibliography{refs}

\clearpage
\appendix
\onecolumn
\raggedbottom
\setlength{\LTpre}{8pt}
\setlength{\LTpost}{8pt}
\section{Evaluation protocol and statistics}
\label{app:stats}

\paragraph{Run blocks and pairing.}
A run covers the 50 tasks in its task file. We match observations by
task file, episode identifier, model and environment seed $s$, and
planning repeat $r$. Repeated identifiers are matched in occurrence
order. The main, component, and harder-task comparisons use the same
12 run blocks for each method (600 episodes). Each difficulty tier
uses the same six blocks (300 episodes). The released environment
budgets and success criteria apply to the corresponding official
tasks. The first repeat uses the released solver seed. For subsequent repeats, the
solver seed at each level is $1000r+s$. Start perturbations, initial
random actions, proposal and solver sampling, and cuDNN settings are
fixed. Formal runs use clean code snapshots and GPU planning.
MuJoCo runs use GPU EGL.

\paragraph{Estimates and tests.}
We report the mean and sample standard deviation of the run-level
success rates. Let $W$ count episodes solved by the candidate method
alone and $L$ count episodes solved by the reference alone. If $N$
is the total number of paired episodes, the gain in percentage points
is $100(W-L)/N$. The one-sided exact paired sign test uses
\[
  p = \Pr\{X\ge W\},\qquad X\sim\operatorname{Binomial}(W+L,1/2).
\]
Ties remain in $N$ and are excluded from the test statistic.
We apply Holm's correction to the planned comparisons in each
reported family and give both raw and adjusted values where
available \citep{holm1979simple}. Task bootstrap intervals resample
task IDs within a tier and preserve the pair and all repeats of each
sampled task.

\paragraph{Selection.}
Hyperparameters are tuned per environment on the evaluation tasks.
We report all seeds and repeats in the specified reporting window for
the chosen configuration. The same tasks can inform configuration
selection and the reported comparisons. The tests therefore describe
paired differences on the evaluated tasks after configuration selection.

\section{Backbones and hyperparameters}
\label{app:settings}
\label{app:implementation}

\begin{center}
\small
\captionof{table}{\textbf{Locked benchmark settings.} $H$ is horizon, $S$ is the
top-layer search budget, $n_f$ is the forward proposal count at L1, and
$\rho$ is the top-level seeding fraction. For all rows, the backward module uses
$\deadzone=0.25$ and multiplicative scoring with \sigmatrain.
Cube low budget uses the $8/8/16$ override. For Push-T, $\penaltyweight=2$ was
selected on the benchmark tasks from $\penaltyweight\in\{0.25,\dots,16\}$,
$M\in\{16,\dots,128\}$ and $\deadzone\in\{0,0.1,0.25\}$.}
\label{tab:settings}
\begin{tabular}{@{}llcccc@{}}
\toprule
Environment & Checkpoint & Active top & Top $(H,S)$ & Forward $(n_f,\rho)$ & Backward $(\ell,M,\gamma)$ \\
\midrule
Push-T & \texttt{hwm\_l2} & 2 & $(8,400)$ & $(256,1.0)$ & $(1,32,2)$ \\
FourRoom and Hard & \texttt{hjepa\_l3} & 3 & $(6,200)$ & $(16,0.5)$ & $(3,8,16)$ \\
AntMaze & \texttt{hjepa\_l4} & 3 & $(5,400)$ & $(16,0.5)$ & $(3,8,1)$ \\
Cube & \texttt{hwm\_l3} & 2 & $(2,800)$ & $(16,0)$ & $(1,8,1)$ \\
Cube (low budget) & \texttt{hwm\_l3} & 2 & $(2,8)$ & $(7,0)$ & $(1,8,1)$ \\
\bottomrule
\end{tabular}
\end{center}

\paragraph{Benchmark settings.}
The official execution limits are 90 steps for Push-T and 30 steps for
Cube. The FourRoom hard tiers allow 210 steps. AntMaze uses the shared official-GD
and forward-proposal override L1 $(H,S)=(4,100)$, L2 $(2,100)$, L3 $(5,400)$, and
L4 horizon one. AntMaze and Cube bypass the top horizon-one layer of
their checkpoints. The longer-offset Push-T difficulty suite uses
\texttt{hjepa\_l3}. Its budget and task settings come from the difficulty
generator configuration.

\paragraph{Forward-head training.}
We train one mixture density network per supported layer and frozen
backbone seed. Each network has eight diagonal Gaussian components.
Latent inputs and flattened action labels are standardized with training
statistics. A 512-unit projection feeds three residual blocks with
layer normalization and GELU, each using widths 512, 1024, and 512.
A final normalization and linear head predict mixture logits, means,
and log standard deviations clipped to $[-4,1]$.

At L1, half the hindsight target offsets match the upper-level stride.
The rest are sampled uniformly from one to six control blocks.
Targets use upper-level predictions with probability $0.3$ and additive
Gaussian noise with probability $0.2$. The noise standard deviation is
half the training target deviation per feature. At the top layer, half
the targets are at the top horizon and the rest come from the training
offset window. The same Gaussian augmentation applies with probability
$0.2$. We hold out 3\% of training episodes for offline validation.
L1 heads use 20,000 updates, batch size 2,048, and a OneCycle schedule
with base rate $10^{-3}$. Top heads use 20,000 updates, batch size 8,192,
bfloat16, square-root batch scaling, 500 warmup steps, and cosine decay.

\paragraph{Backward-head training and calibration.}
The lowest-level backward policy is supervised by the latent and action at the
last junction in a hindsight pair. The top-layer head learns the tail
macro-actions. The reachability head \db{} predicts the number
of steps remaining to a later same-trajectory latent, in the enabled
layer's time units. The scalar \sigmatrain{} is the held-out training
RMSE for the backbone, seed, and layer. The trained heads and their
calibration are frozen during evaluation.

\paragraph{Code.}
Training scripts for the proposal and reachability heads, the calibration
script and the evaluation harness, together with the task files and
configurations of every run, will be released with the paper.

\section{Full results and component ablations}
\label{app:results}

Table~\ref{tab:main-full} lists every comparator with twelve complete runs
on the standard and hard tasks, with paired win/loss counts and sign-test
$p$-values.

\subsection{Component ablations}
\label{app:ablation}

Table~\ref{tab:ablation} removes one component of \Ours{} at a time on the
standard tasks: all backward components (forward only), the reachability
penalty ($\gamma=0$), the goal-side waypoints ($M=0$), or the dead zone
($\kappa=0$).

\providecommand{\tabnote}[1]{\par\smallskip\parbox{\linewidth}{\footnotesize #1}}

\begin{table}[!htbp]
\centering
\caption{\textbf{Component ablations on the standard tasks.} Success (\%),
mean $\pm$ SD over twelve runs (600 paired tasks). Each variant removes one
component from the full planner. W/L counts paired tasks won and lost by
the full planner; $p$ is the one-sided exact sign test, raw and
Holm-corrected over the 16 contrasts of this table.}
\label{tab:ablation}
\small
\setlength{\tabcolsep}{5pt}
\begin{tabular}{@{}llcrrr@{}}
\toprule
Task & Variant & Success (\%) & W/L & $p$ & $p_{\mathrm{Holm}}$ \\
\midrule
Push-T & \Ours{} (full) & $\mathbf{57.7}{\scriptstyle\pm4.3}$ &  &  &  \\
 & Forward only (no $\Bw$, no $\db$) & $52.5{\scriptstyle\pm6.8}$ & 103/72 & $0.012$ & $0.18$ \\
 & $-\db$ ($\gamma=0$) & $57.0{\scriptstyle\pm5.9}$ & 55/51 & $0.39$ & 1 \\
 & $-\Bw$ ($M=0$) & $53.8{\scriptstyle\pm8.5}$ & 84/61 & $0.034$ & $0.48$ \\
 & $\kappa=0$ & $57.3{\scriptstyle\pm5.0}$ & 52/50 & $0.46$ & 1 \\
\midrule
Cube & \Ours{} (full) & $\mathbf{96.8}{\scriptstyle\pm2.0}$ &  &  &  \\
 & Forward only (no $\Bw$, no $\db$) & $\mathbf{96.8}{\scriptstyle\pm2.9}$ & 5/5 & $0.62$ & 1 \\
 & $-\db$ ($\gamma=0$) & $\mathbf{96.8}{\scriptstyle\pm2.0}$ & 0/0 & 1 & 1 \\
 & $-\Bw$ ($M=0$) & $\mathbf{96.8}{\scriptstyle\pm2.9}$ & 5/5 & $0.62$ & 1 \\
 & $\kappa=0$ & $\mathbf{96.8}{\scriptstyle\pm2.0}$ & 0/0 & 1 & 1 \\
\midrule
AntMaze & \Ours{} (full) & $96.3{\scriptstyle\pm3.1}$ &  &  &  \\
 & Forward only (no $\Bw$, no $\db$) & $94.5{\scriptstyle\pm2.6}$ & 28/17 & $0.068$ & $0.88$ \\
 & $-\db$ ($\gamma=0$) & $94.7{\scriptstyle\pm3.8}$ & 28/18 & $0.092$ & 1 \\
 & $-\Bw$ ($M=0$) & $96.5{\scriptstyle\pm2.3}$ & 17/18 & $0.63$ & 1 \\
 & $\kappa=0$ & $\mathbf{97.2}{\scriptstyle\pm1.8}$ & 17/22 & $0.83$ & 1 \\
\midrule
FourRoom & \Ours{} (full) & $\mathbf{100.0}{\scriptstyle\pm0.0}$ &  &  &  \\
 & Forward only (no $\Bw$, no $\db$) & $\mathbf{100.0}{\scriptstyle\pm0.0}$ & 0/0 & 1 & 1 \\
 & $-\db$ ($\gamma=0$) & $\mathbf{100.0}{\scriptstyle\pm0.0}$ & 0/0 & 1 & 1 \\
 & $-\Bw$ ($M=0$) & $\mathbf{100.0}{\scriptstyle\pm0.0}$ & 0/0 & 1 & 1 \\
 & $\kappa=0$ & $99.2{\scriptstyle\pm1.0}$ & 5/0 & $0.031$ & $0.47$ \\
\bottomrule
\end{tabular}
\end{table}

\subsection{CEM at matched compute}
\label{app:cem}

Table~\ref{tab:cem} compares \Ours{} with a cross-entropy-method planner on
the same frozen backbone, with its sample count set so that compute per
episode matches Official GD. CEM is below Official GD on four of the five
tasks and below \Ours{} on all of them.

\begin{table}[!htbp]
\centering
\caption{\textbf{CEM at matched compute.} Success (\%), mean over twelve runs
(600 paired episodes), on the backbone of \Ours{}. CEM samples action
sequences and refits a Gaussian to the elites; its sample count is set so
that model TFLOPs per episode match Official GD within $10\%$ (TF/ep: CEM /
Official GD). W/L counts paired episodes won and lost by \Ours{}; $p$ is the
one-sided exact sign test.}
\label{tab:cem}
\small
\setlength{\tabcolsep}{4pt}
\begin{tabular}{@{}lcccccc@{}}
\toprule
Task & CEM & Official GD & \Ours{} & TF/ep & W/L & $p$ \\
\midrule
Push-T & $32.2{\scriptstyle\pm5.0}$ & $47.3$ & $\mathbf{57.7}$ & 39.3 / 41.4 & 201/48 & $9.5{\times}10^{-24}$ \\
Cube & $66.0{\scriptstyle\pm6.1}$ & $56.5$ & $\mathbf{96.8}$ & 4.2 / 3.9 & 190/5 & $4.6{\times}10^{-50}$ \\
FourRoom & $86.0{\scriptstyle\pm5.8}$ & $94.0$ & $\mathbf{100.0}$ & 21.1 / 21.1 & 84/0 & $5.2{\times}10^{-26}$ \\
FR-Hard & $10.3{\scriptstyle\pm3.2}$ & $55.0$ & $\mathbf{95.8}$ & 22.3 / 23.8 & 515/2 & $3.1{\times}10^{-151}$ \\
FR-H2 & $0.0{\scriptstyle\pm0.0}$ & $3.5$ & $\mathbf{50.5}$ & 25.1 / 25.7 & 303/0 & $6.1{\times}10^{-92}$ \\
\bottomrule
\end{tabular}
\end{table}

\begin{table*}[!htbp]
\centering
\caption{\textbf{All comparators.} Success (\%), mean $\pm$ SD over twelve
runs (600 paired episodes), for every comparator with twelve complete runs.
Official GD runs on the backbone of \Ours{}, given in parentheses. W/L
counts paired episodes won and lost by \Ours{}; $p$ is the one-sided exact
sign test, raw and Holm-corrected within each task.}
\label{tab:main-full}
\small
\setlength{\tabcolsep}{5pt}
\begin{tabular}{@{}llccrrr@{}}
\toprule
Task & Comparator & Success (\%) & \Ours{} (\%) & W/L & $p$ & $p_{\mathrm{Holm}}$ \\
\midrule
Push-T & LeWM (flat) & $40.2{\scriptstyle\pm5.1}$ & $57.7{\scriptstyle\pm4.3}$ & 192/87 & $1.5{\times}10^{-10}$ & $4.5{\times}10^{-10}$ \\
 & H-JEPA L2 & $42.0{\scriptstyle\pm5.2}$ &  & 156/62 & $7.8{\times}10^{-11}$ & $3.1{\times}10^{-10}$ \\
 & H-JEPA L3 & $11.5{\scriptstyle\pm3.7}$ &  & 295/18 & $5.0{\times}10^{-66}$ & $3.0{\times}10^{-65}$ \\
 & H-JEPA L4 & $0.3{\scriptstyle\pm0.8}$ &  & 345/1 & $2.4{\times}10^{-102}$ & $1.9{\times}10^{-101}$ \\
 & HWM L2 & $47.3{\scriptstyle\pm5.7}$ &  & 153/91 & $4.3{\times}10^{-5}$ & $8.7{\times}10^{-5}$ \\
 & HWM L3 & $7.3{\scriptstyle\pm3.7}$ &  & 311/9 & $4.2{\times}10^{-80}$ & $2.9{\times}10^{-79}$ \\
 & HWM L4 & $0.2{\scriptstyle\pm0.6}$ &  & 345/0 & $1.4{\times}10^{-104}$ & $1.3{\times}10^{-103}$ \\
 & Official GD {\scriptsize(HWM L2)} & $47.3{\scriptstyle\pm5.7}$ &  & 153/91 & $4.3{\times}10^{-5}$ & $8.7{\times}10^{-5}$ \\
 & WARP & $62.0{\scriptstyle\pm4.6}$ &  & 101/127 & $0.963$ & $0.963$ \\
 & CEM & $32.2{\scriptstyle\pm5.0}$ &  & 201/48 & $9.5{\times}10^{-24}$ & $4.8{\times}10^{-23}$ \\
\midrule
Cube & LeWM (flat) & $26.8{\scriptstyle\pm4.9}$ & $96.8{\scriptstyle\pm2.0}$ & 426/6 & $8.0{\times}10^{-118}$ & $7.2{\times}10^{-117}$ \\
 & H-JEPA L2 & $42.8{\scriptstyle\pm9.0}$ &  & 334/10 & $1.6{\times}10^{-85}$ & $1.1{\times}10^{-84}$ \\
 & H-JEPA L3 & $51.2{\scriptstyle\pm6.7}$ &  & 282/8 & $5.8{\times}10^{-73}$ & $3.5{\times}10^{-72}$ \\
 & H-JEPA L4 & $54.0{\scriptstyle\pm5.8}$ &  & 268/11 & $1.8{\times}10^{-65}$ & $7.0{\times}10^{-65}$ \\
 & HWM L2 & $53.8{\scriptstyle\pm7.4}$ &  & 270/12 & $5.6{\times}10^{-65}$ & $1.7{\times}10^{-64}$ \\
 & HWM L3 & $56.5{\scriptstyle\pm3.9}$ &  & 243/1 & $8.7{\times}10^{-72}$ & $4.3{\times}10^{-71}$ \\
 & HWM L4 & $35.5{\scriptstyle\pm9.8}$ &  & 376/8 & $2.8{\times}10^{-100}$ & $2.3{\times}10^{-99}$ \\
 & Official GD {\scriptsize(HWM L3)} & $56.5{\scriptstyle\pm3.9}$ &  & 243/1 & $8.7{\times}10^{-72}$ & $4.3{\times}10^{-71}$ \\
 & WARP & $81.2{\scriptstyle\pm6.2}$ &  & 106/12 & $2.9{\times}10^{-20}$ & $2.9{\times}10^{-20}$ \\
 & CEM & $66.0{\scriptstyle\pm6.1}$ &  & 190/5 & $4.6{\times}10^{-50}$ & $9.1{\times}10^{-50}$ \\
\midrule
AntMaze & LeWM (flat) & $19.2{\scriptstyle\pm3.7}$ & $96.3{\scriptstyle\pm3.1}$ & 468/5 & $8.0{\times}10^{-132}$ & $6.4{\times}10^{-131}$ \\
 & H-JEPA L2 & $40.0{\scriptstyle\pm5.6}$ &  & 345/7 & $1.4{\times}10^{-92}$ & $7.0{\times}10^{-92}$ \\
 & H-JEPA L3 & $69.0{\scriptstyle\pm5.6}$ &  & 180/16 & $1.3{\times}10^{-36}$ & $2.6{\times}10^{-36}$ \\
 & H-JEPA L4 & $57.2{\scriptstyle\pm5.9}$ &  & 247/12 & $1.7{\times}10^{-58}$ & $6.7{\times}10^{-58}$ \\
 & HWM L2 & $30.5{\scriptstyle\pm6.0}$ &  & 401/6 & $1.9{\times}10^{-110}$ & $1.1{\times}10^{-109}$ \\
 & HWM L3 & $32.2{\scriptstyle\pm5.0}$ &  & 388/3 & $2.0{\times}10^{-111}$ & $1.4{\times}10^{-110}$ \\
 & HWM L4 & $17.7{\scriptstyle\pm4.2}$ &  & 473/1 & $9.7{\times}10^{-141}$ & $8.8{\times}10^{-140}$ \\
 & Official GD & $68.7{\scriptstyle\pm6.1}$ &  & 180/14 & $3.3{\times}10^{-38}$ & $9.8{\times}10^{-38}$ \\
 & WARP & $84.2{\scriptstyle\pm3.9}$ &  & 95/22 & $2.7{\times}10^{-12}$ & $2.7{\times}10^{-12}$ \\
\bottomrule
\end{tabular}
\end{table*}

\begin{table*}[!htbp]
\centering
\caption{\textbf{All comparators (continued).} Success (\%), mean $\pm$ SD over twelve
runs (600 paired episodes), for every comparator with twelve complete runs.
Official GD runs on the backbone of \Ours{}, given in parentheses. W/L
counts paired episodes won and lost by \Ours{}; $p$ is the one-sided exact
sign test, raw and Holm-corrected within each task.}

\small
\setlength{\tabcolsep}{5pt}
\begin{tabular}{@{}llccrrr@{}}
\toprule
Task & Comparator & Success (\%) & \Ours{} (\%) & W/L & $p$ & $p_{\mathrm{Holm}}$ \\
\midrule
FourRoom & LeWM (flat) & $42.2{\scriptstyle\pm15.8}$ & $100.0{\scriptstyle\pm0.0}$ & 347/0 & $3.5{\times}10^{-105}$ & $3.1{\times}10^{-104}$ \\
 & H-JEPA L2 & $81.3{\scriptstyle\pm10.0}$ &  & 112/0 & $1.9{\times}10^{-34}$ & $1.3{\times}10^{-33}$ \\
 & H-JEPA L3 & $94.0{\scriptstyle\pm2.8}$ &  & 36/0 & $1.5{\times}10^{-11}$ & $4.4{\times}10^{-11}$ \\
 & H-JEPA L4 & $84.2{\scriptstyle\pm7.0}$ &  & 95/0 & $2.5{\times}10^{-29}$ & $1.5{\times}10^{-28}$ \\
 & HWM L2 & $70.2{\scriptstyle\pm6.8}$ &  & 179/0 & $1.3{\times}10^{-54}$ & $1.0{\times}10^{-53}$ \\
 & HWM L3 & $97.2{\scriptstyle\pm2.5}$ &  & 17/0 & $7.6{\times}10^{-6}$ & $1.5{\times}10^{-5}$ \\
 & HWM L4 & $92.7{\scriptstyle\pm6.2}$ &  & 44/0 & $5.7{\times}10^{-14}$ & $2.3{\times}10^{-13}$ \\
 & Official GD {\scriptsize(H-JEPA L3)} & $94.0{\scriptstyle\pm2.8}$ &  & 36/0 & $1.5{\times}10^{-11}$ & $4.4{\times}10^{-11}$ \\
 & WARP & $100.0{\scriptstyle\pm0.0}$ &  & 0/0 & $1$ & $1$ \\
 & CEM & $86.0{\scriptstyle\pm5.8}$ &  & 84/0 & $5.2{\times}10^{-26}$ & $2.6{\times}10^{-25}$ \\
\midrule
FR-Hard & LeWM (flat) & $0.0{\scriptstyle\pm0.0}$ & $95.8{\scriptstyle\pm2.8}$ & 575/0 & $8.1{\times}10^{-174}$ & $7.3{\times}10^{-173}$ \\
 & H-JEPA L2 & $3.3{\scriptstyle\pm1.8}$ &  & 555/0 & $8.5{\times}10^{-168}$ & $5.9{\times}10^{-167}$ \\
 & H-JEPA L3 & $55.0{\scriptstyle\pm5.9}$ &  & 250/5 & $1.5{\times}10^{-67}$ & $4.6{\times}10^{-67}$ \\
 & H-JEPA L4 & $43.2{\scriptstyle\pm15.5}$ &  & 322/6 & $3.1{\times}10^{-87}$ & $1.2{\times}10^{-86}$ \\
 & HWM L2 & $1.2{\scriptstyle\pm1.0}$ &  & 568/0 & $1.0{\times}10^{-171}$ & $8.3{\times}10^{-171}$ \\
 & HWM L3 & $23.5{\scriptstyle\pm5.3}$ &  & 440/6 & $5.9{\times}10^{-122}$ & $2.9{\times}10^{-121}$ \\
 & HWM L4 & $53.8{\scriptstyle\pm8.8}$ &  & 264/12 & $2.8{\times}10^{-63}$ & $5.5{\times}10^{-63}$ \\
 & Official GD {\scriptsize(H-JEPA L3)} & $55.0{\scriptstyle\pm5.9}$ &  & 250/5 & $1.5{\times}10^{-67}$ & $4.6{\times}10^{-67}$ \\
 & WARP & $92.0{\scriptstyle\pm4.5}$ &  & 37/14 & $8.8{\times}10^{-4}$ & $8.8{\times}10^{-4}$ \\
 & CEM & $10.3{\scriptstyle\pm3.2}$ &  & 515/2 & $3.1{\times}10^{-151}$ & $1.9{\times}10^{-150}$ \\
\midrule
FR-H2 & LeWM (flat) & $0.0{\scriptstyle\pm0.0}$ & $50.5{\scriptstyle\pm7.2}$ & 303/0 & $6.1{\times}10^{-92}$ & $5.5{\times}10^{-91}$ \\
 & H-JEPA L2 & $0.0{\scriptstyle\pm0.0}$ &  & 303/0 & $6.1{\times}10^{-92}$ & $5.5{\times}10^{-91}$ \\
 & H-JEPA L3 & $3.5{\scriptstyle\pm2.6}$ &  & 282/0 & $1.3{\times}10^{-85}$ & $5.1{\times}10^{-85}$ \\
 & H-JEPA L4 & $27.7{\scriptstyle\pm10.6}$ &  & 202/65 & $8.0{\times}10^{-18}$ & $8.0{\times}10^{-18}$ \\
 & HWM L2 & $0.0{\scriptstyle\pm0.0}$ &  & 303/0 & $6.1{\times}10^{-92}$ & $5.5{\times}10^{-91}$ \\
 & HWM L3 & $0.0{\scriptstyle\pm0.0}$ &  & 303/0 & $6.1{\times}10^{-92}$ & $5.5{\times}10^{-91}$ \\
 & HWM L4 & $11.2{\scriptstyle\pm6.5}$ &  & 256/20 & $1.2{\times}10^{-53}$ & $3.6{\times}10^{-53}$ \\
 & Official GD {\scriptsize(H-JEPA L3)} & $3.5{\scriptstyle\pm2.6}$ &  & 282/0 & $1.3{\times}10^{-85}$ & $5.1{\times}10^{-85}$ \\
 & WARP & $28.7{\scriptstyle\pm3.6}$ &  & 169/38 & $3.2{\times}10^{-21}$ & $6.5{\times}10^{-21}$ \\
 & CEM & $0.0{\scriptstyle\pm0.0}$ &  & 303/0 & $6.1{\times}10^{-92}$ & $5.5{\times}10^{-91}$ \\
\midrule
Cube, low budget & LeWM (flat) & $17.5{\scriptstyle\pm5.3}$ & $93.8{\scriptstyle\pm2.8}$ & 464/6 & $4.8{\times}10^{-129}$ & $4.3{\times}10^{-128}$ \\
 & H-JEPA L2 & $43.2{\scriptstyle\pm3.9}$ &  & 324/20 & $3.7{\times}10^{-72}$ & $1.9{\times}10^{-71}$ \\
 & H-JEPA L3 & $52.2{\scriptstyle\pm7.6}$ &  & 264/14 & $2.9{\times}10^{-61}$ & $8.8{\times}10^{-61}$ \\
 & H-JEPA L4 & $49.2{\scriptstyle\pm7.3}$ &  & 292/24 & $5.3{\times}10^{-60}$ & $1.1{\times}10^{-59}$ \\
 & HWM L2 & $48.2{\scriptstyle\pm7.0}$ &  & 292/18 & $3.4{\times}10^{-65}$ & $1.3{\times}10^{-64}$ \\
 & HWM L3 & $47.5{\scriptstyle\pm7.9}$ &  & 280/2 & $5.1{\times}10^{-81}$ & $3.6{\times}10^{-80}$ \\
 & HWM L4 & $35.8{\scriptstyle\pm8.2}$ &  & 363/15 & $4.5{\times}10^{-88}$ & $3.6{\times}10^{-87}$ \\
 & Official GD & $47.5{\scriptstyle\pm7.9}$ &  & 280/2 & $5.1{\times}10^{-81}$ & $3.6{\times}10^{-80}$ \\
 & WARP & $80.5{\scriptstyle\pm7.2}$ &  & 105/25 & $3.7{\times}10^{-13}$ & $3.7{\times}10^{-13}$ \\
\bottomrule
\end{tabular}
\end{table*}

\section{Difficulty Levels}
\label{app:difficulty}
\label{app:hard}

Each difficulty level is a set of 50 tasks produced by the official task
generator with one parameter changed (Table~\ref{tab:tier-definitions}).
FR-Hard and FR-H2 are FourRoom levels with three door crossings and expert
goal offsets of 90 and 110 steps. The official FourRoom split uses two doors
and offset 75.

Table~\ref{tab:tier-all} reports every level, including those at the
forward-only ceiling, with per-level SDs and the per-environment slopes.

\providecommand{\tabnote}[1]{\par\smallskip\parbox{\linewidth}{\footnotesize #1}}

\begin{table}[!htbp]
\centering
\caption{\textbf{Success on every difficulty level.} Mean $\pm$ SD over six
runs (seeds 42--44, two planner seeds each; 300 paired tasks per level),
including levels where forward only is at the ceiling. $\Delta$ is the
gain of \Ours{} over forward only in points; W/L counts paired tasks won
and lost by the full planner; $p_{\mathrm{Holm}}$ is the one-sided exact
sign test, Holm-corrected across all 23 levels. Within each environment,
levels are ordered by forward-only success. Level is the generator
parameter: goal offset in steps, or the start--goal distance band for
AntMaze (Table~\ref{tab:tier-definitions}). Lower block: per-environment
weighted least squares of $\Delta$ on $100-{}$forward-only success,
weighted by the number of matched tasks per level; both sides contain
forward-only success, so the slope measures association only.}
\label{tab:tier-all}
\small
\setlength{\tabcolsep}{5pt}
\begin{tabular}{@{}llccccr@{\hspace{10pt}}r@{}}
\toprule
Environment & Level & Official GD & Forward only & \Ours{} & $\Delta$ & W/L & $p_{\mathrm{Holm}}$ \\
\midrule
FourRoom & 90 & $53.0{\scriptstyle\pm6.5}$ & $95.3{\scriptstyle\pm4.1}$ & $\mathbf{95.7}{\scriptstyle\pm3.7}$ & +0.3 & 4/3 & 1 \\
 & 95 & $34.7{\scriptstyle\pm3.7}$ & $89.7{\scriptstyle\pm2.9}$ & $\mathbf{91.0}{\scriptstyle\pm4.1}$ & +1.3 & 10/6 & 1 \\
 & 100 & $19.3{\scriptstyle\pm4.3}$ & $83.3{\scriptstyle\pm4.7}$ & $\mathbf{87.3}{\scriptstyle\pm4.3}$ & +4.0 & 17/5 & $0.11$ \\
 & 105 & $9.7{\scriptstyle\pm2.9}$ & $61.7{\scriptstyle\pm8.5}$ & $\mathbf{70.7}{\scriptstyle\pm7.9}$ & +9.0 & 34/7 & $2.7{\times}10^{-4}$ \\
 & 110 & $3.0{\scriptstyle\pm2.4}$ & $38.3{\scriptstyle\pm8.8}$ & $\mathbf{51.0}{\scriptstyle\pm8.5}$ & +12.7 & 46/8 & $1.6{\times}10^{-6}$ \\
 & 115 & $1.0{\scriptstyle\pm1.1}$ & $10.7{\scriptstyle\pm8.5}$ & $\mathbf{21.3}{\scriptstyle\pm8.8}$ & +10.7 & 37/5 & $4.9{\times}10^{-6}$ \\
\midrule
AntMaze & 3 & $66.0{\scriptstyle\pm8.0}$ & $\mathbf{95.7}{\scriptstyle\pm2.7}$ & $93.7{\scriptstyle\pm3.2}$ & $-$2.0 & 9/15 & 1 \\
 & 4 & $39.7{\scriptstyle\pm2.7}$ & $89.7{\scriptstyle\pm4.5}$ & $\mathbf{90.0}{\scriptstyle\pm6.6}$ & +0.3 & 23/22 & 1 \\
 & 5 & $22.3{\scriptstyle\pm5.9}$ & $\mathbf{88.3}{\scriptstyle\pm4.8}$ & $87.0{\scriptstyle\pm5.6}$ & $-$1.3 & 25/29 & 1 \\
 & 5--6 & $14.7{\scriptstyle\pm1.6}$ & $83.7{\scriptstyle\pm3.4}$ & $\mathbf{88.0}{\scriptstyle\pm5.2}$ & +4.3 & 29/16 & $0.40$ \\
 & 6 & $3.0{\scriptstyle\pm3.7}$ & $64.7{\scriptstyle\pm2.4}$ & $\mathbf{69.3}{\scriptstyle\pm8.0}$ & +4.7 & 57/43 & $0.83$ \\
\midrule
Cube & 24 & $29.7{\scriptstyle\pm9.0}$ & $93.0{\scriptstyle\pm6.3}$ & $\mathbf{93.3}{\scriptstyle\pm6.0}$ & +0.3 & 3/2 & 1 \\
 & 26 & $19.0{\scriptstyle\pm7.2}$ & $79.0{\scriptstyle\pm14.6}$ & $\mathbf{84.7}{\scriptstyle\pm10.4}$ & +5.7 & 20/3 & $0.0044$ \\
 & 28 & $14.3{\scriptstyle\pm8.8}$ & $59.7{\scriptstyle\pm26.0}$ & $\mathbf{68.3}{\scriptstyle\pm16.8}$ & +8.7 & 36/10 & $0.0016$ \\
 & 30 & $7.7{\scriptstyle\pm3.9}$ & $40.7{\scriptstyle\pm26.9}$ & $\mathbf{48.7}{\scriptstyle\pm18.1}$ & +8.0 & 38/14 & $0.010$ \\
 & 32 & $2.0{\scriptstyle\pm2.5}$ & $23.7{\scriptstyle\pm16.8}$ & $\mathbf{27.0}{\scriptstyle\pm12.6}$ & +3.3 & 28/18 & $0.83$ \\
\midrule
Push-T & 40 & $30.3{\scriptstyle\pm6.1}$ & $38.7{\scriptstyle\pm4.8}$ & $\mathbf{51.0}{\scriptstyle\pm5.6}$ & +12.3 & 67/30 & $0.0021$ \\
 & 50 & $24.3{\scriptstyle\pm6.0}$ & $34.0{\scriptstyle\pm6.1}$ & $\mathbf{42.0}{\scriptstyle\pm4.4}$ & +8.0 & 47/23 & $0.039$ \\
 & 60 & $18.0{\scriptstyle\pm6.3}$ & $30.0{\scriptstyle\pm5.8}$ & $\mathbf{39.0}{\scriptstyle\pm8.6}$ & +9.0 & 47/20 & $0.010$ \\
 & 68 & $16.0{\scriptstyle\pm5.9}$ & $20.0{\scriptstyle\pm6.4}$ & $\mathbf{25.7}{\scriptstyle\pm6.6}$ & +5.7 & 44/27 & $0.34$ \\
 & 82 & $17.7{\scriptstyle\pm5.3}$ & $19.0{\scriptstyle\pm2.4}$ & $\mathbf{28.3}{\scriptstyle\pm3.4}$ & +9.3 & 52/24 & $0.013$ \\
 & 75 & $11.3{\scriptstyle\pm4.3}$ & $18.3{\scriptstyle\pm4.5}$ & $\mathbf{19.0}{\scriptstyle\pm2.8}$ & +0.7 & 34/32 & 1 \\
 & 90 & $11.7{\scriptstyle\pm6.1}$ & $13.7{\scriptstyle\pm6.4}$ & $\mathbf{18.0}{\scriptstyle\pm5.5}$ & +4.3 & 37/24 & $0.62$ \\
\bottomrule
\end{tabular}

\vspace{10pt}
\begin{tabular}{@{}lccc@{}}
\toprule
Environment & Levels & Slope (pp per 10 pp of forward-only failure) & $p$ \\
\midrule
FourRoom & 6 & +1.4 & $0.017$ \\
AntMaze & 5 & +2.2 & $0.091$ \\
Cube & 5 & +0.4 & $0.55$ \\
Push-T & 7 & $-$3.0 & $0.062$ \\
\bottomrule
\end{tabular}
\end{table}

\begin{center}
\small
\captionof{table}{\textbf{Difficulty levels.} Episode budgets and success
criteria are those of the official benchmark.}
\label{tab:tier-definitions}
\begin{tabular}{@{}llc@{}}
\toprule
Environment & Generator change & Levels \\
\midrule
FourRoom & Three door crossings; expert goal offsets 90--115 steps, step 5 & 6 \\
AntMaze & Start-to-goal distance bands 3, 4, 5, $[5,6]$ and 6 & 5 \\
Cube & Pickup-centred goal offsets 24--32 steps, step 2 & 5 \\
Push-T & Goal offsets 40, 50, 60, 68, 75, 82 and 90 steps & 7 \\
\bottomrule
\end{tabular}
\end{center}

A longer AntMaze band yielded too few expert successes to construct a
50-task set and is not used. The difficulty analysis orders levels by
forward-only success, measures the gain of the full planner in points and
relates it to the forward-only failure rate.
Within-environment fits use paired-count weighted least squares and
Spearman rank association. The pooled fit includes environment fixed
effects. The predictor and the response both contain forward-only success, so the
slope measures association, not a causal effect.

\begin{figure}[h]
\centering
\includegraphics[width=\textwidth]{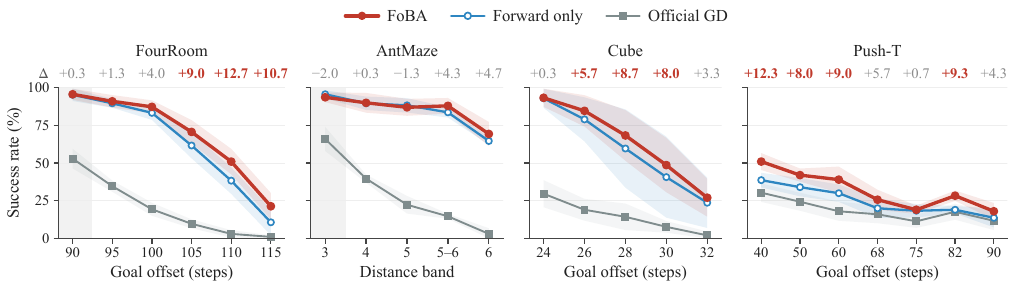}
\caption{Success on every difficulty level, including the levels at which
forward proposals alone already exceed 95\% (level 0).}
\label{fig:tiers-all}
\end{figure}

\section{Planning Efficiency and Compute}
\label{app:efficiency}

\textbf{Accounting.} We count model FLOPs per episode for every forward
rollout of the world model, every gradient iteration of the official solver
(forward and backward pass), and every call of the proposal and reachability
heads. The counts use the iterations actually executed in each replanning
step, not the configured maximum, and are summed over the episode.
Table~\ref{tab:efficiency} reports the ratio of official-GD to \Ours{}
FLOPs per episode at the locked budget over twelve runs, with 95\% intervals
from a task bootstrap.

\begin{table}[t]
\centering
\caption{\textbf{Compute and success at the locked budget.} Compute ratio:
model FLOPs per episode of Official GD divided by those of \Ours{} (twelve
runs; task-bootstrap 95\% CI). Success per FLOP: success per unit compute
of \Ours{} relative to Official GD.}
\label{tab:efficiency}
\small
\setlength{\tabcolsep}{4pt}
\begin{tabular}{@{}lccc@{}}
\toprule
& Success (\%) & Compute & Success \\
Task & GD $\to$ \Ours{} & ratio [95\% CI] & per FLOP \\
\midrule
Push-T  & $47.3\to\mathbf{57.7}$ & $1.0\times$ {\scriptsize[1.0, 1.0]} & $1.2\times$ \\
Cube    & $56.5\to\mathbf{96.8}$ & $1.0\times$ {\scriptsize[1.0, 1.0]} & $1.7\times$ \\
AntMaze & $68.7\to\mathbf{96.3}$ & $1.6\times$ {\scriptsize[1.5, 1.7]} & $2.2\times$ \\
FR-Hard & $55.0\to\mathbf{95.8}$ & $1.2\times$ {\scriptsize[1.2, 1.3]} & $2.1\times$ \\
FR-H2   & $\phantom{0}3.5\to\mathbf{50.5}$ & $1.1\times$ {\scriptsize[1.1, 1.1]} & $15.9\times$ \\
\bottomrule
\end{tabular}
\end{table}

\textbf{Where the savings come from.} At the lowest level, forward proposals
replace sampling and gradient descent with one batched scoring pass over
$n_{\mathrm f}+1$ candidates. At the top level they seed a fraction $\rho$ of
the official samples, so gradient descent starts closer to a solution and
terminates earlier. Backward anchors add one call of $\Bw$, the rollouts
needed to match or rank $Q\times P$ splices, and one evaluation of $\db$ per
candidate. All of these are forward passes batched with the pool. On
AntMaze, where the official solver runs the most gradient iterations, this
yields the largest saving ($1.6\times$ fewer FLOPs per episode).

\textbf{Wall-clock time.} In a same-GPU measurement on Push-T (one run,
50 tasks), an episode took 87.8\,s with the official planner and 64.0\,s
with \Ours{}, a $1.37\times$ speed-up. FLOPs per episode are equal on
Push-T, so the saving comes from replacing sequential gradient iterations
with batched forward passes, which use the GPU more fully.

\textbf{Larger budgets for the official planner.} Figure~\ref{fig:efficiency}
scales the official solver's search budget by $2\times$, $4\times$ and
$8\times$ (six runs per point). Its success at
$1\times/2\times/4\times/8\times$ is $49.7/51.7/44.7/52.3$ on Push-T,
$55.3/61.0/54.7/49.0$ on Cube, $57.0/68.0/67.7/70.0$ on FR-Hard and
$4.0/8.7/9.3/11.0$ on FR-H2, against $57.3$, $96.3$, $96.0$ and $50.0$ for
\Ours{} at $1\times$ in the same runs.

\section{Mechanism diagnostics}
\label{app:mechanism}

For a paired comparison, rescue divides the episodes solved only by the full planner
by the number of forward-only failures. Harm divides the episodes solved only
with forward proposals by the number of forward-only successes. A stall is an interval of ten environment steps with
no improvement in the best distance to goal. Release is the fraction
of forward-only stalls that the full planner does not exhibit. We also measure
terminal and minimum distance, normalized distance-curve area, steps
in jointly successful episodes, and the share of replanning steps won by a backward splice.
Distance metrics use the environment's state diagnostics offline.
Distance strata retain tied task distances within a group.

Tables~\ref{tab:probes}--\ref{tab:probes-stalls} report the probes on the
difficulty levels of Table~\ref{tab:tier-all}.

\begin{table}[!htbp]
\centering
\caption{\textbf{Rescues and harms of backward anchors on the difficulty
levels.} All levels of an environment pooled (six runs per level). Rescue:
episodes solved by \Ours{} among those forward only fails; harm: episodes
lost by \Ours{} among those forward only solves. Net gain is the paired
success difference; $p$ is the two-sided exact sign test, Holm-corrected
within the probe family. Intervals resample task clusters (95\%).}
\label{tab:probes}
\small
\setlength{\tabcolsep}{4.5pt}
\begin{tabular}{@{}lrcrcrcr@{}}
\toprule
& \multicolumn{2}{c}{Rescue} & \multicolumn{2}{c}{Harm} & \multicolumn{3}{c}{Net gain} \\
\cmidrule(lr){2-3}\cmidrule(lr){4-5}\cmidrule(l){6-8}
Environment & Count & Rate (\%) & Count & Rate (\%) & Pairs & pp & $p_{\mathrm{Holm}}$ \\
\midrule
FourRoom & 148/663  & 22.3 {\scriptsize[18.3, 26.3]} & 34/1137  & \phantom{0}3.0 {\scriptsize[1.9, 4.2]}   & 1800 & $+6.3$ {\scriptsize[4.6, 8.1]}  & $8.1{\times}10^{-17}$ \\
AntMaze  & 143/234  & 61.1 {\scriptsize[54.1, 68.2]} & 125/1266 & \phantom{0}9.9 {\scriptsize[8.1, 11.7]}  & 1500 & $+1.2$ {\scriptsize[$-$1.2, 3.7]} & $0.95$ \\
Push-T   & 328/1579 & 20.8 {\scriptsize[18.2, 23.2]} & 180/521  & 34.5 {\scriptsize[30.1, 39.4]}           & 2100 & $+7.0$ {\scriptsize[4.9, 9.1]}  & $9.2{\times}10^{-10}$ \\
Cube     & 125/612  & 20.4 {\scriptsize[15.9, 25.3]} & 47/888   & \phantom{0}5.3 {\scriptsize[3.6, 7.1]}   & 1500 & $+5.2$ {\scriptsize[2.9, 7.5]}  & $3.7{\times}10^{-8}$ \\
\bottomrule
\end{tabular}
\end{table}

\begin{table}[!htbp]
\centering
\caption{\textbf{Steps to goal and use of backward anchors.} Steps: difference
in environment steps to reach the goal (\Ours{} minus forward only) on
pairs solved by both; $p$ is the two-sided Wilcoxon signed-rank test,
Holm-corrected within the probe family. Selection: share of logged
replanning calls in which a backward-anchored candidate was executed;
only aggregate counters are available outside FourRoom, so those rates
have no task-level interval.}
\label{tab:probes-steps}
\small
\setlength{\tabcolsep}{5pt}
\begin{tabular}{@{}lrcrrc@{}}
\toprule
& \multicolumn{3}{c}{Steps to goal} & \multicolumn{2}{c}{Anchor selected} \\
\cmidrule(lr){2-4}\cmidrule(l){5-6}
Environment & Pairs & $\Delta$ steps [95\% CI] & $p_{\mathrm{Holm}}$ & Calls & Rate (\%) \\
\midrule
FourRoom & 1103 & $-6.6$ {\scriptsize[$-$7.8, $-$5.2]}   & $2.3{\times}10^{-22}$ & 8/4872     & 0.16 {\scriptsize[0.06, 0.31]} \\
AntMaze  & 1141 & $-23.4$ {\scriptsize[$-$28.5, $-$18.0]} & $1.3{\times}10^{-22}$ & 156/30234  & 0.52 \\
Push-T   & 341  & $+0.8$ {\scriptsize[$-$0.4, 2.0]}       & $0.54$                & 3914/16674 & 23.5\phantom{0} \\
Cube     & 841  & $-1.0$ {\scriptsize[$-$1.1, $-$0.8]}    & $6.6{\times}10^{-44}$ & 1751/3000  & 58.4\phantom{0} \\
\bottomrule
\end{tabular}
\end{table}

\begin{table}[!htbp]
\centering
\caption{\textbf{Closed-door stalls on FourRoom, by difficulty level.} Episodes
(out of 300 per level) containing a closed-door stall: 20 steps with net
displacement of at most 5\,px, with wall contact near a door. $\Delta$ is the change in the stall rate from forward only to
\Ours{}; $p$ is the two-sided exact sign test, Holm-corrected within the
stall family. Released: forward-only stall episodes whose paired \Ours{}
episode has no closed-door stall.}
\label{tab:probes-stalls}
\small
\setlength{\tabcolsep}{5pt}
\begin{tabular}{@{}lccrr@{}}
\toprule
Goal offset & Stalled episodes & $\Delta$ (pp) [95\% CI] & $p_{\mathrm{Holm}}$ & Released \\
& forward only $\to$ \Ours{} & & & \\
\midrule
90  & \phantom{00}8 $\to$ \phantom{00}5 & $-1.0$ {\scriptsize[$-$2.3, 0.0]}     & 1                     & 1/8 (12.5\%) \\
95  & \phantom{0}15 $\to$ \phantom{0}10 & $-1.7$ {\scriptsize[$-$4.7, 1.3]}     & 1                     & 5/15 (33.3\%) \\
100 & \phantom{0}33 $\to$ \phantom{0}19 & $-4.7$ {\scriptsize[$-$8.7, $-$0.7]}  & $0.39$                & 13/33 (39.4\%) \\
105 & \phantom{0}87 $\to$ \phantom{0}58 & $-9.7$ {\scriptsize[$-$15.7, $-$4.3]} & $0.0015$              & 27/87 (31.0\%) \\
110 & 151 $\to$ 110                     & $-13.7$ {\scriptsize[$-$19.7, $-$8.0]} & $2.9{\times}10^{-5}$ & 39/151 (25.8\%) \\
115 & 218 $\to$ 173                     & $-15.0$ {\scriptsize[$-$20.7, $-$9.0]} & $2.5{\times}10^{-5}$ & 31/218 (14.2\%) \\
\midrule
All & 512 $\to$ 375                     & $-7.6$ {\scriptsize[$-$9.6, $-$5.8]}  & $7.2{\times}10^{-20}$ & 116/512 (22.7\%) \\
\bottomrule
\end{tabular}
\end{table}

\section{WARP: Setup and Published Results}
\label{app:warp}

We run the public code of WARP \citep{li2026warpjepa} in our evaluation harness on the
same frozen backbone as \Ours{} for each benchmark, using the released
best-of-$K$ planner (snapshot \texttt{c60468b}). The lower heads generate
$K=16$ candidates and the top head $K=32$. Candidates are ranked by frozen
rollouts without gradient refinement. The heads and their encoded caches
are trained per checkpoint and seed on the same offline data as our
proposal and reachability heads. These runs use the tasks,
seeds and rounds of Table~\ref{tab:main}.

\textbf{WARP + backward module.} WARP itself is unchanged; the backward
module splices its anchors onto prefixes of WARP's candidates and its
reachability head ranks the pool, with backward settings fixed before the
Push-T tuning of Appendix~\ref{app:settings} and not retuned for WARP
(Push-T level 1, $M{=}32$, $\gamma{=}4$; Cube level 1, $M{=}8$,
$\gamma{=}1$; both FourRoom layouts level 3, $M{=}8$, $\gamma{=}16$;
$\kappa{=}0.25$). With $M{=}\gamma{=}0$ it reproduces WARP's actions and
outcomes exactly on a ten-task check.

Table~\ref{tab:warp-pub} lists the published numbers for reference. They are
not directly comparable to ours: they use their own checkpoints, solver
settings and task coverage, and some combine official and held-out tasks.

\begin{table}[h]
\centering
\small
\caption{Success (\%) reported in the original papers, under their own
settings. No paired test against our runs is possible.}
\label{tab:warp-pub}
\begin{tabular}{@{}lcc@{}}
\toprule
Task & WARP-JEPA \citep{li2026warpjepa} & CriticJEPA \citep{liu2026criticjepa} \\
\midrule
Push-T   & 64.7 (64.0 on official tasks) & 57.3 \\
Cube     & 80.7 & 100 / 92.0 \\
AntMaze  & 88.7 & 89.1 \\
FourRoom & 100  & 100 \\
\bottomrule
\end{tabular}
\end{table}

\section{Limitations and Scope}
\label{app:limits}

\textbf{Configuration choice.} The benchmarks provide no validation split.
As for all planners in our comparison, the per-environment settings of
\Ours{} (Appendix~\ref{app:settings}) were chosen on the evaluation tasks.
The shared structure, calibration protocol and dead-zone width $\kappa$ are
identical across environments. Every configuration is reported with all of
its runs.

\textbf{Harder tasks.} The difficulty levels change parameters of the
official task generators, such as the number of door crossings, route
length, goal displacement and rotation. They probe one kind of difficulty,
longer and more obstructed routes, and do not cover changes in dynamics or
appearance. The longest AntMaze setting we generated had too few successful
expert trajectories to define tasks and is not used.

\textbf{Baseline coverage.} Every main-table cell is the mean of twelve
runs on the same tasks and seeds. The WARP
paper reports Push-T results under its own training and evaluation
settings, which differ from the frozen-backbone harness used here.

\textbf{Simulation only.} All results are in simulation with world models
trained on offline data. Transfer to hardware, real sensing and
dynamics disturbances is untested.

\end{document}